\PassOptionsToPackage{hyphens}{url}\documentclass[11pt, logo, onecolumn, copyright, colorlinks=true, allcolors=blue]{nvidiatechreport}

\usepackage{graphicx}
\usepackage{subcaption,ragged2e}
\usepackage[round]{natbib}
\usepackage{booktabs}
\usepackage{multirow}
\usepackage{adjustbox}
\usepackage{amsmath}
\usepackage{url}
\usepackage{float}
\usepackage{placeins}
\usepackage{xspace}
\usepackage{tabularx}
\usepackage{tcolorbox}

\graphicspath{{figures/}}
\titleformat{\subsubsection}{\bfseries}{\thesubsubsection.}{0.5em}{#1}[]
\setlist[itemize]{topsep=3pt, itemsep=2pt, parsep=0pt}
\setlist[enumerate]{topsep=3pt, itemsep=2pt, parsep=0pt}

\newcommand{\pitrain}{\pi^{\text{train}}}
\newcommand{\murollout}{\mu^{\text{inf}}}
\newcommand{\Wmax}{W_{\max}}
\newcommand{\Ttrain}{T_{\text{train}}}
\newcommand{\Troll}{T_{\text{rollout}}}
\newcommand{\Tstep}{T_{\text{step}}}

\newcommand{\Tovhtrain}{T_{\text{ovh}}^{\text{train}}}
\newcommand{\Tovhroll}{T_{\text{ovh}}^{\text{rollout}}}
\newcommand{\Ntrain}{N_{\text{train}}}
\newcommand{\Nroll}{N_{\text{rollout}}}
\newcommand{\Qmax}{Q_{\max}}
\newcommand{\E}{\mathbb{E}}
\newcommand{\Fig}[1]{Figure~\ref{#1}}
\newcommand{\Tab}[1]{Table~\ref{#1}}
\newcommand{\Sec}[1]{Section~\ref{#1}}
\newcommand{\App}[1]{Appendix~\ref{#1}}

\definecolor{nvgreen}{HTML}{76B900}
\definecolor{nvgreendark}{HTML}{4A7A00}
\definecolor{nvgreentint}{HTML}{EAF4D3}
\definecolor{nvblue}{HTML}{0071C5}
\definecolor{nvpurple}{HTML}{5D1682}
\definecolor{nvgraydark}{HTML}{5E5E5E}
\definecolor{nvgraybg}{HTML}{EEEEEE}
\definecolor{nvalert}{HTML}{B5291C}

\hypersetup{allcolors=nvgreendark, pdftitle={Asynchronous RL Done Right: Balance the Nodes Before Bounding Staleness}}

\title{Asynchronous RL Done Right: Balance the Nodes Before Bounding Staleness}
\author[ ]{Kazuki~Fujii\textsuperscript{*}, Hayate~Iso\textsuperscript{*},
  Yueying~Li, Pavani~Majety, Pantea~Zardoshti, Zichao~Yue, Shreya~Gupta, Rahul~Raman,
  Akash~Mehra, Parth~Mannan, Terry~Kong, Jon~Barker, Vitaly~Kurin, Jorge~Albericio~Latorre, Preyesh~Dalmia, Jonathan~Raiman, Saurabh~Mishra, Ashwath~Aithal, Mohammad~Shoeybi, Bita~Darvish~Rouhani}
\affil[ ]{\textsuperscript{*}Equal contribution}
\date{}

\begin{document}

\begin{abstract}
\textbf{Abstract.}
Disaggregated asynchronous RL (Async RL) assigns training and rollout to dedicated GPU nodes to reduce GPU idle time in LLM post-training, yet training data staleness and its effect on training stability remain poorly understood.
Prior work focuses on upper bounds such as maximum weight staleness ($\Wmax$), but actual training data staleness is determined by the balance between trainer consumption and rollout generation rates, controlled by the train:rollout node ratio.
We formalize how the node ratio shifts execution between train-bound and rollout-bound regimes and determines step time and staleness via a steady-state queueing relation, validating this analysis across 59 reasoning RL runs (Qwen3-4B, Qwen3-30B-A3B) and multi-turn agentic RL.
Once rollout regeneration no longer limits batch supply, relaxing $\Wmax$ yields no throughput gain in either regime and increases staleness in the train-bound regime, while overly tight $\Wmax$ settings discard completed rollouts.
In reasoning RL, balancing the node ratio over a train-bound allocation improves steady-state update throughput by $1.80$--$2.15\times$, reduces 300-step wall-clock time by $1.70$--$2.11\times$, and accelerates time to target AIME accuracy by $1.47$--$2.24\times$ at comparable or higher final accuracy, while maintaining training data staleness at approximately 2--3 on the rollout-bound side of the balance point.
Across all 59 runs, all eight collapses occur under train-bound allocations above staleness 15.
Sample-level loss maintains stability at higher staleness than token-level loss, and train--rollout log-probability mismatch normalized by each run's early-step mean anticipates every collapse before training reward declines across all eight observed collapses.
Multi-turn agentic RL exhibits the same bottleneck and queueing behavior, where higher in-flight concurrency raises empty-buffer staleness.
Disaggregated Async RL should therefore balance the node ratio first to prevent excessive training data staleness, and set $\Wmax$ as an upper bound on staleness.

\end{abstract}

\maketitle

\begingroup
\setlength{\intextsep}{4pt}
\begin{figure}[H]
\centering
\includegraphics[width=0.95\linewidth]{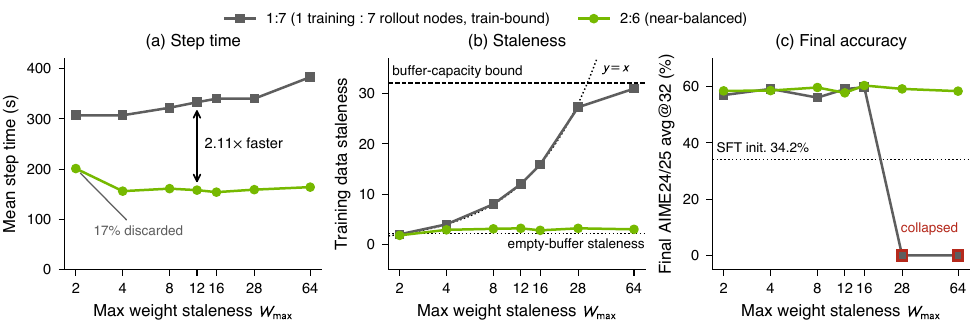}
\caption{Qwen3-4B reasoning RL on eight GB300 nodes with sample-level loss across $\Wmax \in [2, 64]$.
\textbf{(a)} Near-balanced 2:6 reduces mean step time relative to train-bound 1:7 ($2.11\times$ faster at $\Wmax=12$), while $\Wmax=2$ increases step time by discarding stale rollouts.
\textbf{(b)} At 1:7, staleness rises to $\Wmax$ up to buffer capacity; at 2:6, it remains low.
\textbf{(c)} High-staleness 1:7 runs ($\Wmax \ge 28$) collapse, while 2:6 reaches comparable AIME accuracy across all $\Wmax$.}
\label{fig:teaser}
\end{figure}
\endgroup

\section{Introduction}
\label{sec:intro}

Reinforcement learning (RL) is now a standard stage of large language model (LLM) post-training for mathematical reasoning~\citep{shao2024deepseekmath,deepseek2025r1,kimi2025k15,yu2025dapo} and agentic software engineering (SWE)~\citep{jimenez2024swebench,glm2026glm5,kimi2026k25,nvidia2026nemotron3super}.
Each RL step consists of trajectory generation (rollout) and gradient-based policy updates (training).
In synchronous RL, executing these phases sequentially leaves GPUs idle while waiting for long-tail trajectories to complete.
Disaggregated asynchronous RL (Async RL) removes this synchronization barrier by executing rollout and training concurrently on dedicated GPU nodes~\citep{noukhovitch2024async,fu2025areal,zhong2025streamrl,piche2025pipelinerl}, at the cost of updating the policy on trajectories sampled under earlier weights.
Combined with backend, numerical, and mixture-of-experts (MoE) routing discrepancies~\citep{yao2025offpolicy,he2025nondeterminism,ma2025r3}, this weight-version lag introduces train--rollout mismatch that can impair learning stability~\citep{zheng2025prosperity}.

Existing Async RL systems limit off-policy drift by imposing a maximum weight staleness $\Wmax$, which bounds the weight-version gap between generation and training~\citep{fu2025areal}.
However, two systems configured with the same $\Wmax$ can incur substantially different \emph{training data staleness}---the staleness of the trajectories actually consumed by the trainer.
Under a fixed cluster budget, the train:rollout node ratio controls the balance between rollout supply and trainer demand.
When rollout supply exceeds trainer demand, completed trajectories accumulate in the data buffer and become increasingly stale.
Conversely, when trainer demand exceeds rollout supply, the data buffer remains nearly empty, but training GPUs may idle while waiting for new batches.
Prior work has characterized the throughput--staleness trade-off in asynchronous RL systems~\citep{dong2026staleness} and analyzed off-policy learning under controlled trajectory delays~\citep{noukhovitch2024async,zheng2025prosperity}, yet how the training data staleness induced by node allocation translates into downstream learning outcomes remains poorly characterized.
Specifically, how should a fixed node budget be allocated between training and rollout to accelerate wall-clock training while maintaining stability?
How does the training objective affect tolerance to the resulting staleness?
Which online signals detect impending instability before it becomes apparent in training reward?

To address these questions, we formulate step time across training and rollout bottleneck regimes and relate training data staleness to in-flight concurrency and data buffer occupancy via a steady-state queueing relation.
We conduct 59 reasoning RL experiments on eight GB300 nodes with Qwen3-4B and Qwen3-30B-A3B~\citep{qwen2025qwen3}, sweeping the train:rollout node ratio, $\Wmax$, loss aggregation, and Rollout Routing Replay (R3)~\citep{ma2025r3}, and further examine throughput and queueing dynamics in multi-turn agentic RL on SWE tasks with Nemotron-3.5-Lightning-30B-A3B~\citep{nvidia2026nemotron35} on 16 GB200 nodes.
Our central finding is that \emph{node allocation should be balanced before tuning $\Wmax$}.
\Fig{fig:teaser}a--b illustrates this effect on Qwen3-4B.
Reallocating a single node from rollout to training, from 1:7 to 2:6, more than doubles steady-state update throughput ($2.15\times$ averaged across $\Wmax \in \{12, 16, 28\}$) while keeping training data staleness at 2.8--3.2 across $\Wmax \ge 4$.
At the train-bound 1:7 allocation, tightening $\Wmax$ caps staleness only by discarding completed rollouts while leaving training as the throughput bottleneck.
At 2:6, an overly tight maximum weight staleness ($\Wmax=2$) instead degrades throughput by forcing unnecessary regeneration.
On Qwen3-30B-A3B without R3 at $\Wmax=28$, the 2:6 and 3:5 allocations achieve nearly identical step times (277\,s and 275\,s), yet their training data staleness differs by an order of magnitude (21.8 compared with 2.1), demonstrating that maximizing throughput alone does not ensure low staleness.
The same queueing behavior extends to multi-turn agentic RL, where higher in-flight concurrency raises empty-buffer staleness even when the data buffer remains nearly empty.

The stability impact of high staleness depends strongly on the training objective.
Across our 59 reasoning RL runs, 8 of 15 runs with training data staleness above 15 collapse, compared with 0 of 44 runs below 15, as illustrated for Qwen3-4B under sample-level loss in \Fig{fig:teaser}c.
At the same staleness of 15.9 on Qwen3-4B, sample-level loss reaches 59.8\% AIME accuracy, whereas token-level loss collapses to 0.0\%.
Staleness alone, however, cannot identify when a high-staleness run will diverge.
We find that train--rollout log-probability mismatch, normalized by each run's early-step mean, provides a substantially more reliable early signal of impending downstream accuracy drops ahead of training-reward decline.
In summary, this paper makes four contributions:
\begin{itemize}
  \item \textbf{Throughput and staleness formulation.} In \Sec{sec:system_formulation}, we formulate step time across training and rollout bottleneck regimes and derive a steady-state queueing relation linking training data staleness to in-flight concurrency, data buffer occupancy, and regeneration.
  \item \textbf{Resource allocation and wall-clock efficiency.} Across 59 reasoning RL experiments in \Sec{sec:results} and multi-turn agentic RL experiments in \Sec{sec:swe}, we quantify how node allocation and $\Wmax$ jointly determine update throughput, end-to-end training time, time to target accuracy, and training data staleness.
  \item \textbf{Staleness tolerance and R3 runtime coupling.} In Sections~\ref{sec:res_tolerance} and~\ref{sec:r3} and \App{app:r3_transport}, we characterize how loss aggregation affects stability under high staleness and show that R3 under default routing-metadata transport simultaneously reduces train--rollout mismatch and shifts the system bottleneck, confounding stability attribution.
  \item \textbf{Online instability diagnostics.} In \Sec{sec:res_anatomy}, we compare online indicators of impending downstream accuracy drops and show that log-probability mismatch normalized by each run's early-step mean maintains high early-warning discrimination (area under the ROC curve, AUROC) in high-staleness regimes where staleness alone fails to separate collapsing from stable runs.
\end{itemize}
In \Sec{sec:recipe}, we synthesize these findings into a six-step workflow for configuring node allocation, $\Wmax$, and online monitoring under a fixed cluster budget.

\section{Related Work}
\label{sec:related}

\subsection{LLM RL Systems and Parallelism}
\label{sec:related_systems}

In LLM RL post-training, rollout consists of memory-bandwidth-bound autoregressive decoding, while training consists of compute-bound forward and backward passes.
Modern systems therefore combine specialized backends for each phase.
Distributed training backends such as Megatron-LM~\citep{shoeybi2019megatron,narayanan2021megatron} integrate tensor, pipeline, and data parallelism with expert parallelism~\citep{lepikhin2021gshard} for MoE models and context parallelism~\citep{liu2023ring,brandon2023striped} for long sequences.
For rollout, serving engines such as vLLM~\citep{kwon2023vllm} and SGLang~\citep{zheng2024sglang} handle autoregressive generation.
Additional rollout optimizations include prefill--decode disaggregation~\citep{zhong2024distserve,mitra2026disaggregation} and speculative decoding for RL~\citep{iso2026specrl}.
Orthogonally, low-precision execution in FP8 and NVFP4 accelerates both training and rollout~\citep{xi2026jetrl,qiu2026fp8rl,li2026nvfp4rl,cook2026nvfp4}.
Post-training frameworks such as NeMo-RL~\citep{nvidia2025nemorl}, slime~\citep{zhu2025slime}, and miles~\citep{radixark2026miles} unify these training and serving backends for large-scale RL runs~\citep{glm2026glm5,nvidia2026nemotron3super,nvidia2026nemotron3ultra,nvidia2026nemotron35,thinkingmachines2026inkling2small}.

\subsection{Asynchronous RL and Training Data Staleness}
\label{sec:related_async}

To eliminate the synchronization barriers caused by long-tail trajectories in synchronous RL, disaggregated Async RL assigns rollout and training to dedicated GPU nodes for concurrent execution~\citep{noukhovitch2024async,zhong2025streamrl}.
For large-scale reasoning, AReaL~\citep{fu2025areal} decouples rollout from policy updates and enforces a maximum weight-version gap $\Wmax$ by throttling new rollout requests whenever dispatching a request would exceed $\Wmax$.
In contrast, miles enforces $\Wmax$ upon batch dequeue by returning stale prompt groups for regeneration.
PipelineRL~\citep{piche2025pipelinerl} reduces idle time via in-flight weight updates; it briefly pauses active rollouts to broadcast updated weights and resumes generation in place without waiting for active trajectories to finish.
Several studies examine how training data staleness affects training stability under asynchronous execution.
\citet{dong2026staleness} decompose total staleness into \emph{pre-queue} staleness from generation and \emph{in-queue} staleness while completed prompt groups wait in the data buffer.
\citet{zheng2025prosperity} analyze training collapse under stale trajectories, while VCPO~\citep{huang2026vcpo} stabilizes off-policy updates via variance control.
In addition to explicit $\Wmax$ filtering, data buffer capacity backpressure bounds staleness.
These lines of work address complementary pieces of asynchronous RL but leave their interaction under a fixed cluster budget unexamined.
Specifically, system designs such as AReaL~\citep{fu2025areal} and StreamRL~\citep{zhong2025streamrl} focus on request throttling and disaggregated execution rather than how the interaction between node allocation and $\Wmax$ determines training data staleness.
Analytical and stability studies such as \citet{dong2026staleness} and \citet{zheng2025prosperity} decompose staleness or examine collapse under stale trajectories, but do not trace how train-bound and rollout-bound node ratios translate into wall-clock time to target accuracy, loss-aggregation tolerance, and online collapse detection.
To our knowledge, prior work has not systematically characterized how the train:rollout node ratio and $\Wmax$ jointly determine step time, training data staleness, and downstream stability in disaggregated Async RL.
Under in-flight weight updates, a single trajectory can span multiple weight versions, so measured staleness depends on the chosen reference point and aggregation granularity, as detailed in \App{app:staleness_defs}.

\subsection{Train--Rollout Mismatch and Algorithmic Stabilization}
\label{sec:related_mismatch}

In disaggregated Async RL, asynchronous updates and separate training and rollout backends cause the rollout policy to diverge from the training policy.
This discrepancy, termed \emph{train--rollout mismatch}, can trigger training instability or collapse.
The probability ratio between the training-backend policy $\pitrain_{v}$ at weight version $v$ and the rollout-engine policy $\murollout_{v-s}$ at weight version $v-s$ factors into two components,
\begin{equation}
  \frac{\pitrain_{v}}{\murollout_{v-s}}
  = \underbrace{\frac{\pitrain_{v}}{\pitrain_{v-s}}}_{\text{policy drift over } s \text{ versions}}
  \cdot \underbrace{\frac{\pitrain_{v-s}}{\murollout_{v-s}}}_{\text{training--inference mismatch}}.
  \label{eq:mismatch_decomp}
\end{equation}
The first factor captures off-policy drift from the weight-version gap $s$.
The second captures training--inference mismatch~\citep{he2025nondeterminism}, which persists even at $s=0$ due to implementation, numerical, and MoE routing differences~\citep{zheng2025gspo} between the two backends.
To improve training stability, GRPO~\citep{shao2024deepseekmath} and DAPO~\citep{yu2025dapo} combine PPO-style clipped surrogate objectives~\citep{schulman2017ppo} with tailored loss aggregation and overlong filtering.
Truncated importance sampling (TIS)~\citep{ionides2008tis,yao2025offpolicy} directly bounds the probability ratio in Eq.~\eqref{eq:mismatch_decomp}, while score centering~\citep{marek2026scorecentering} corrects additive log-probability drift.
For MoE models, R3~\citep{ma2025r3} mitigates routing-induced discrepancy by replaying rollout-time expert assignments during training.
Although DAPO reports gains from token-level loss aggregation on long chain-of-thought reasoning, recent pipelines such as DeepSeek-V4~\citep{deepseek2026v4} and MiMo-V2.6~\citep{xiaomi2026mimov26} retain sample-level aggregation.
Prior RL post-training studies often omit initial SFT checkpoint specifications, data buffer handling across checkpoint resumes, and exact staleness definitions; these omissions impede cross-study comparison and reproduction.
We document these details in \App{app:staleness_defs}--\App{app:agentic_setup} and empirically characterize how the train:rollout node ratio determines training data staleness, amplifies train--rollout mismatch, and leads to training collapse or downstream accuracy degradation.

\section{Throughput and Staleness Formulation}
\label{sec:system_formulation}

\begin{figure}[htbp]
  \centering
  \includegraphics[width=\textwidth]{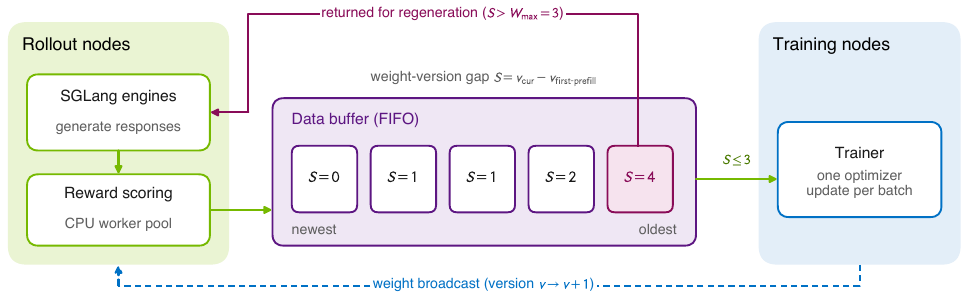}
  \caption{Disaggregated Async RL with a FIFO data buffer. Rollout engines enqueue scored prompt groups while the trainer dequeues batches, applies optimizer updates, and broadcasts the new weights. Upon dequeue, any prompt group whose weight-version gap $S$ exceeds $\Wmax$ is returned for regeneration.}
  \label{fig:data_buffer_arch}
\end{figure}

Disaggregated Async RL partitions $N$ GPU nodes into $\Ntrain$ training nodes and $\Nroll$ rollout nodes ($N = \Ntrain + \Nroll$).
As illustrated in \Fig{fig:data_buffer_arch}, rollout engines continuously generate trajectories, score completed prompt groups, and enqueue them into the FIFO data buffer.
At each step, the trainer dequeues a batch of $B$ valid groups. Any dequeued group whose weight-version gap exceeds $\Wmax$ is returned for regeneration.
Below, we formalize how the train:rollout node ratio determines step time and training data staleness, and analyze how configuration parameters affect both metrics across bottleneck regimes.

\subsection{Throughput and Bottleneck Regimes}
\label{sec:throughput_bottlenecks}

Training and rollout execute concurrently on dedicated GPU nodes.
The wall-clock time per optimizer update is bounded by the slower phase and follows
\begin{equation}
  \Tstep \approx \max\!\left(\Ttrain(\Ntrain) + \Tovhtrain,\; \Troll(\Nroll) + \Tovhroll\right).
  \label{eq:step_time}
\end{equation}
Here, $\Ttrain(\Ntrain)$ is the forward + backward time per batch on the trainer, $\Troll(\Nroll)$ is the rollout generation time required to supply $B$ valid groups, and $\Tovhtrain$ and $\Tovhroll$ denote the distinct non-overlapped overheads on the trainer side (weight broadcast, batch transfer and preparation, and trainer-side MoE R3 metadata processing) and the rollout side (weight-update pauses and rollout-side R3 metadata serialization and transport), respectively.
The two branches define the \emph{train step time} ($\Ttrain(\Ntrain) + \Tovhtrain$) and end-to-end \emph{rollout step time} ($\Troll(\Nroll) + \Tovhroll$).
Equation~\eqref{eq:step_time} separates execution into a \textbf{train-bound} regime ($\Ttrain + \Tovhtrain > \Troll + \Tovhroll$) and a \textbf{rollout-bound} regime ($\Troll + \Tovhroll > \Ttrain + \Tovhtrain$).
For fixed $N$ and overheads, step time is minimized at the \textbf{balance point} $\Ttrain(\Ntrain) + \Tovhtrain = \Troll(\Nroll) + \Tovhroll$.
When an allocation's train and rollout step times lie within 5\% of each other ($\Ttrain + \Tovhtrain \approx \Troll + \Tovhroll$), we refer to it descriptively as a \emph{near-balanced} train-bound or rollout-bound allocation rather than a separate regime.

System optimizations such as parallelism tuning, low-precision execution, prefill--decode disaggregation, speculative decoding, and R3 change the relative train and rollout step times $(\Ttrain + \Tovhtrain)/(\Troll + \Tovhroll)$ and shift the balance point.
Tuning the node ratio under a suboptimal system configuration produces a suboptimal allocation and caps cluster throughput below its achievable peak.
Accordingly, training and rollout runtime optimizations and parallelism configurations should be fixed before selecting the node ratio.

\subsection{Queueing Relation for Training Data Staleness}
\label{sec:staleness_relation}

We define the staleness $S$ of a prompt group as the weight-version gap between initial prefill and trainer consumption, where each optimizer step increments the weight version by one.
Let $C$ denote the number of in-flight prompt groups, $Q$ the number of completed groups queued in the data buffer, and $\lambda$ the number of prompt groups dequeued per optimizer step (the $B$ valid groups consumed by the trainer plus any stale groups returned for regeneration).
In steady state, a prompt group spends an average of $(C + Q)/\lambda$ optimizer steps between prefill and consumption~\citep{little1961proof}, giving expected staleness
\begin{equation}
  \E[S] \;\approx\; h \;+\; \underbrace{\frac{C}{\lambda}}_{\text{pre-queue}} \;+\; \underbrace{\frac{Q}{\lambda}}_{\text{in-queue}}.
  \label{eq:staleness_relation}
\end{equation}
Here, $h$ is a small framework-dependent offset determined by the version-recording convention and discrete step boundaries.
Rather than being derived analytically from configuration alone, $h$ is fitted empirically from rollout-bound runs ($h = 0.84$ across our miles sweeps in \App{app:decomposition}, and near zero in our NeMo-RL sweeps in \Sec{sec:swe}).
Without regeneration, the trainer consumes every group entering the buffer and $\lambda = B$.
When $\Wmax$ binds, stale groups are returned for regeneration and re-enter the buffer on later steps, so the number of dequeued groups per step exceeds the batch size ($\lambda > B$).

When $Q$ and $\lambda$ are measured from runtime logs, Eq.~\eqref{eq:staleness_relation} holds as a steady-state consistency relation.
In two boundary regimes, however, $Q$ and $\lambda$ follow directly from system parameters, and given $h$, Eq.~\eqref{eq:staleness_relation} predicts staleness from configuration parameters alone.
\begin{itemize}
  \item \textbf{Rollout-bound regime.} When trainer demand exceeds rollout supply and every completed prompt group satisfies $S \le \Wmax$, the trainer consumes groups immediately upon arrival ($Q \approx 0$, $\lambda = B$) and Eq.~\eqref{eq:staleness_relation} reduces to $\E[S] \approx h + C/B$. We call this no-regeneration baseline the \emph{empty-buffer staleness}. Apart from the fixed offset $h$, it depends only on in-flight concurrency $C$ and batch size $B$, and is independent of $\Wmax$.
  \item \textbf{Train-bound regime.} When rollout supply exceeds trainer demand, buffer occupancy $Q$ grows until either the maximum weight staleness $\Wmax$ triggers regeneration or the queue reaches buffer capacity $\Qmax$. Expected staleness then saturates near
  \[\min\!\big(\Wmax,\; h + (C + \Qmax)/B\big).\]
\end{itemize}
Near the balance point between these regimes, $Q$ is sensitive to minor mismatches between rollout supply and trainer demand and cannot be predicted from configuration parameters alone.
Equation~\eqref{eq:staleness_relation} also explains why agentic workloads incur higher empty-buffer staleness.
Long, high-variance trajectories require a larger concurrency-to-batch ratio $C/B$ to avoid trainer starvation, and this higher $C/B$ inflates the pre-queue term even in the rollout-bound regime.

\subsection{Wall-Clock Progress and Configuration Parameters}
\label{sec:knobs}

RL throughput optimization aims either to reach a target downstream task performance $P$ in less wall-clock time or to achieve higher $P$ within a fixed time budget.
Following PipelineRL~\citep{piche2025pipelinerl}, the wall-clock rate of performance improvement factors via the number of optimizer updates $U$ as
\begin{equation}
  \frac{dP}{dt}
  \;=\;
  \underbrace{\frac{dP}{dU}}_{\text{per-update efficiency}}
  \;\cdot\;
  \underbrace{\frac{dU}{dt}}_{\text{update throughput}}.
  \label{eq:dqdt}
\end{equation}
While update throughput $dU/dt = 1/\Tstep$ can be measured in a short profiling run, per-update efficiency $dP/dU$ depends on the model, initialization, objective, learning rate, and staleness distribution.
Because measuring $dP/dU$ requires a long training run, short profiling runs alone cannot identify the $dP/dt$-optimal configuration.
From Eqs.~\eqref{eq:step_time} and~\eqref{eq:staleness_relation}, varying $\Wmax$, the node ratio, and in-flight concurrency $C$ changes step time and staleness across bottleneck regimes as summarized in \Tab{tab:knobs}.

\begin{table}[htbp]
\caption{Effects of configuration changes on step time and staleness across bottleneck regimes.}
\label{tab:knobs}
\centering
\small
\renewcommand{\arraystretch}{1.15}
\begin{tabularx}{\textwidth}{@{}>{\raggedright\arraybackslash}p{0.20\textwidth}>{\raggedright\arraybackslash}X>{\raggedright\arraybackslash}X>{\raggedright\arraybackslash}p{0.12\textwidth}@{}}
\toprule
Configuration change & Train-bound & Rollout-bound & Section \\
\midrule
Increase $\Wmax$ & Step time is unchanged, and staleness increases with $\Wmax$ up to the buffer-capacity bound. & Step time and staleness are unchanged once $\Wmax$ exceeds the staleness of completed groups. & Sec.~\ref{sec:cap_sweep} \\
\midrule
Lower $\Wmax$ below the staleness of completed groups & Step time is unchanged, and staleness decreases to $\Wmax$ as stale groups are evicted. & Step time increases as regeneration increases trainer idle time, and staleness decreases. & Sec.~\ref{sec:cap_sweep} \\
\midrule
Shift a node from rollout to training & Step time decreases as $\Ttrain$ decreases, and buffer queue $Q$ and staleness decrease. & Step time increases as $\Troll$ increases, and staleness remains at the empty-buffer level. & Sec.~\ref{sec:res_node_ratio} \\
\midrule
Increase concurrency $C$ & Step time is unchanged, and the buffer-capacity staleness bound $h + (C+\Qmax)/B$ increases. & Step time decreases as rollout throughput increases, and empty-buffer staleness $h + C/B$ increases. & Sec.~\ref{sec:swe} \\
\bottomrule
\end{tabularx}
\end{table}

\section{Experimental Setup}
\label{sec:setup}

To verify that the analytical formulation in \Sec{sec:system_formulation} holds in practice and to empirically characterize training stability under staleness, we conduct experiments on single-turn mathematical reasoning (reasoning RL) in miles and multi-turn agentic software engineering (agentic RL) in NeMo-RL.
Covering both workloads tests the formulation across distinct trajectory structures and frameworks, while the reasoning RL experiments additionally examine how staleness, loss aggregation, and R3 affect train--rollout mismatch and collapse.
Full hardware specifications, hyperparameters, parallelism configurations, and evaluation settings appear in Appendices~\ref{app:setup}--\ref{app:agentic_setup}.

\subsection{Reasoning RL}
\label{sec:setup_math}

We initialize policy training from Qwen3-4B-SFT and Qwen3-30B-A3B-SFT, obtained by supervised fine-tuning of Qwen3-4B-Base and Qwen3-30B-A3B-Base~\citep{qwen2025qwen3} on reasoning data, and train on DAPO-Math~\citep{yu2025dapo}.
We evaluate downstream task performance $P$ every 25 optimizer steps as the mean of AIME 2024 and AIME 2025 avg@32.
We conduct all reasoning RL experiments on eight GB300 nodes across train:rollout node ratios of 1:7, 2:6, and 3:5.
Each optimizer step consumes $B=192$ prompt groups ($G=16$ responses per prompt), with at most $C=256$ groups in flight and a FIFO data buffer capacity of $\Qmax=5{,}760$ groups.
We hold both $C$ and $\Qmax$ fixed across all node ratios.
We optimize the policy with GRPO in BF16 without KL or entropy regularization, applying token-level TIS to correct for train--rollout mismatch.
For a training batch $\mathcal{B}$ of $B$ prompts, each prompt $x \in \mathcal{B}$ has $G$ responses $\{y_i\}_{i=1}^{G}$ sampled from $\murollout$ with binary rewards $\{R_i\}_{i=1}^{G}$ and group-normalized advantages $\hat{A}_i = (R_i - \operatorname{mean}(\{R_j\}_{j=1}^{G})) / \operatorname{std}(\{R_j\}_{j=1}^{G})$.
The per-token surrogate objective is given by
\begin{equation}
  \ell_{i,t}(\theta)
  = w_{i,t}\,\min\!\Big(r_{i,t}(\theta)\,\hat{A}_i,\;\operatorname{clip}\!\big(r_{i,t}(\theta),\, 1-\epsilon_{\text{low}},\, 1+\epsilon_{\text{high}}\big)\,\hat{A}_i\Big).
  \label{eq:grpo_surrogate}
\end{equation}
Here, $r_{i,t}(\theta)$ is the trainer importance ratio relative to the step-start parameters $\theta_{\text{old}}$, and $w_{i,t}$ is the detached token-level TIS weight with truncation threshold $c_{\text{TIS}}$ ($c_{\text{TIS}} = 2$ in our experiments), defined as
\begin{equation}
  r_{i,t}(\theta) = \frac{\pitrain_{\theta}(y_{i,t} \mid x, y_{i,<t})}{\pitrain_{\theta_{\text{old}}}(y_{i,t} \mid x, y_{i,<t})},
  \qquad
  w_{i,t} = \min\!\left(\frac{\pitrain_{\theta_{\text{old}}}(y_{i,t} \mid x, y_{i,<t})}{\murollout(y_{i,t} \mid x, y_{i,<t})},\; c_{\text{TIS}}\right).
  \label{eq:grpo_ratios}
\end{equation}
Each rollout batch is used for a single optimizer update; thus $\theta = \theta_{\text{old}}$ on the forward pass, and $r_{i,t}(\theta) = 1$ lies strictly inside $[1-\epsilon_{\text{low}},\, 1+\epsilon_{\text{high}}]$.
PPO-style clipping therefore remains inactive, and Eq.~\eqref{eq:grpo_surrogate} reduces to a policy gradient scaled by the detached TIS weight $w_{i,t}$.
Under this formulation, we compare \emph{sample-level} loss aggregation (as in GRPO) and \emph{token-level} loss aggregation (as in DAPO), defined as
\begin{equation}
  \mathcal{J}_{\text{sample}}(\theta) = \frac{1}{BG}\sum_{x\in\mathcal{B}}\sum_{i=1}^{G}\frac{1}{|y_i|}\sum_{t=1}^{|y_i|} \ell_{i,t}(\theta),
  \qquad
  \mathcal{J}_{\text{token}}(\theta) = \frac{1}{\sum_{x\in\mathcal{B}}\sum_{i=1}^{G}|y_i|}\sum_{x\in\mathcal{B}}\sum_{i=1}^{G}\sum_{t=1}^{|y_i|} \ell_{i,t}(\theta).
  \label{eq:loss_agg}
\end{equation}
For Qwen3-30B-A3B, we run each configuration both with and without R3.
\Tab{tab:conditions} lists the 59 runs, with each configuration executed once.

\begin{table}[htbp]
\caption{Swept $\Wmax$ values across train:rollout node ratios for reasoning RL.}
\label{tab:conditions}
\centering
\small
\setlength{\tabcolsep}{4.5pt}
\begin{tabular}{llccc}
\toprule
Model & Loss & 1:7 & 2:6 & 3:5 \\
\midrule
Qwen3-4B & sample-level & 2, 4, 8, 12, 16, 28, 64 & 2, 4, 8, 12, 16, 28, 64 & 12, 16, 28 \\
Qwen3-4B & token-level & 12, 16, 20, 28 & 12, 16, 20, 28 & -- \\
Qwen3-30B-A3B (R3 off/on) & sample-level & 12, 16, 28 & 12, 16, 28 & 12, 16, 28 \\
Qwen3-30B-A3B (R3 off/on) & token-level & 12, 16, 20, 28 & 12, 16, 20, 28 & -- \\
\bottomrule
\end{tabular}
\end{table}

\subsection{Agentic RL}
\label{sec:setup_swe}

For multi-turn agentic RL, we train Nemotron-3.5-Lightning-30B-A3B~\citep{nvidia2026nemotron35} on a dataset of 11,589 SWE-bench-style software-engineering tasks~\citep{jimenez2024swebench}, where the agent resolves repository issues inside isolated sandboxes.
We conduct these experiments on 16 GB200 nodes across train:rollout node ratios of 4:12, 6:10, 8:8, and 12:4.
For each node ratio, we train for 60 optimizer steps with $B=48$ prompt groups, $\Wmax=32$, and four single-GPU inference engines per rollout node.
We set in-flight concurrency to four prompt groups per rollout engine, yielding $C = 16 \times \Nroll$.
For policy optimization, we use a token-level loss with clipped importance-sampling (IS) weights, a TIS truncation threshold of $c_{\text{TIS}} = 6$, score centering, and a leave-one-out baseline.
In these 60-step agentic RL experiments, we do not perform downstream task evaluation and instead observe throughput, training data staleness, and bottleneck-regime transitions.

\section{Throughput and Staleness in Reasoning RL}
\label{sec:results}

This section examines how the train:rollout node ratio and $\Wmax$ affect step time, wall-clock training time, and training data staleness in reasoning RL.

\subsection{Node Ratio and Step Time}
\label{sec:res_node_ratio}

\begin{figure}[htbp]
  \centering
  \includegraphics[width=0.90\textwidth]{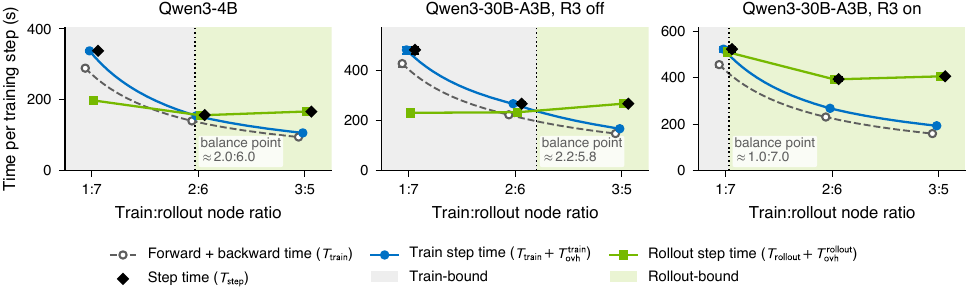}
  \caption{Forward + backward time ($\Ttrain$), train step time ($\Ttrain + \Tovhtrain$), rollout step time ($\Troll + \Tovhroll$), and overall step time ($\Tstep \approx \max(\Ttrain + \Tovhtrain, \Troll + \Tovhroll)$) across train:rollout node ratios under sample-level loss (averaged across $\Wmax \in \{12, 16, 28\}$). Varying the node ratio shifts the bottleneck between train-bound and rollout-bound operation.}
  \label{fig:node_ratio}
\end{figure}

\Fig{fig:node_ratio} and \Tab{tab:throughput} report the step-time breakdown and training data staleness across node ratios on Qwen3-4B and Qwen3-30B-A3B under sample-level loss, with step times averaged across $\Wmax \in \{12, 16, 28\}$.
As listed in \Tab{tab:parallelism} in \App{app:parallelism}, each training replica and rollout engine fits within a single node, so we hold intra-node parallelism fixed across node ratios and vary only the number of data-parallel replicas and rollout engines.
Across both models, increasing the number of training nodes $\Ntrain$ scales data parallelism proportionally and reduces forward + backward time $\Ttrain$ nearly inversely with $\Ntrain$, from 289\,s to 95\,s on Qwen3-4B and from 428\,s to 149\,s on Qwen3-30B-A3B, lowering train step time ($\Ttrain + \Tovhtrain$) from 338\,s to 107\,s and from 483\,s to 168\,s, respectively.
Under a fixed global concurrency limit, adding rollout nodes primarily lowers per-engine concurrency and reduces rollout step time only modestly.
Under a fixed cluster budget, reallocating nodes from rollout to training moves the system across the balance point from train-bound to rollout-bound operation.

\begin{table}[htbp]
\caption{Mean step-time breakdown under Eq.~\eqref{eq:step_time} ($\Tstep \approx \max(\Ttrain + \Tovhtrain, \Troll + \Tovhroll)$, averaged across $\Wmax \in \{12, 16, 28\}$) and staleness across train:rollout node ratios under sample-level loss. Superscript $^{\dagger}$ excludes runs under sustained buffer backpressure, and $^{\ddagger}$ denotes values computed up to the collapse checkpoint.}
\label{tab:throughput}
\centering
\small
\setlength{\tabcolsep}{3.4pt}
\adjustbox{max width=\textwidth}{\begin{tabular}{llrrrrrcl}
\toprule
 & & Step time & Fwd+bwd & Train step & Rollout step & Trainer & Staleness at & \\
Model & Ratio & $\Tstep$ (s) & $\Ttrain$ (s) & $\Ttrain{+}\Tovhtrain$ (s) & $\Troll{+}\Tovhroll$ (s) & idle (\%) & $\Wmax$ = 12 / 16 / 28 & Regime \\
\midrule
Qwen3-4B & 1:7 & 338$^{\ddagger}$ & 289$^{\ddagger}$ & 338$^{\ddagger}$ & 198$^{\dagger}$ & 0.0 & 12.0 / 15.9 / 27.3$^{\ddagger}$ & train-bound \\
 & 2:6 & 157 & 140 & 155 & 156 & 1.4 & 3.2 / 2.8 / 3.2 & rollout-bound (near-balanced) \\
 & 3:5 & 167 & 95 & 107 & 167 & 36.0 & 2.2 / 2.2 / 2.2 & rollout-bound \\
\midrule
Qwen3-30B-A3B, & 1:7 & 483 & 428 & 483 & 231$^{\dagger}$ & 0.0 & 12.0 / 16.0 / 27.6 & train-bound \\
R3 off & 2:6 & 268 & 224 & 268 & 234$^{\dagger}$ & 0.0 & 11.4 / 14.9 / 21.8 & train-bound (mild) \\
 & 3:5 & 268 & 149 & 168 & 268 & 37.3 & 2.2 / 2.1 / 2.1 & rollout-bound \\
\bottomrule
\end{tabular}
}
\end{table}

At the train-bound 1:7 allocation on both Qwen3-4B and Qwen3-30B-A3B, the rollout generation rate exceeds the trainer consumption rate, and completed prompt groups accumulate in the data buffer.
Training data staleness therefore rises to the configured $\Wmax$, reaching 12.0, 15.9, and 27.3 on Qwen3-4B and 12.0, 16.0, and 27.6 on Qwen3-30B-A3B across $\Wmax=12$, 16, and 28.
On Qwen3-4B, inverse interpolation of train step time ($\Ttrain + \Tovhtrain$) against rollout step time ($\Troll + \Tovhroll$) under Eq.~\eqref{eq:step_time} places the balance point ($\Ttrain + \Tovhtrain = \Troll + \Tovhroll$) at 1.97 training nodes and 6.03 rollout nodes.
Among integer allocations, 2:6 is optimal, cutting mean step time from 338\,s to 157\,s for a $2.15\times$ update-throughput speedup over 1:7.
Matching trainer consumption to rollout generation at 2:6 also keeps training data staleness low at 2.8--3.2 across all three $\Wmax$ settings.
Shifting an additional node to training at 3:5 causes the trainer consumption rate to exceed the rollout generation rate and makes the system rollout-bound.
The trainer then idles for 36.0\% of each step, which lowers GPU utilization and increases mean step time from 157\,s to 167\,s while maintaining staleness at 2.2.

On Qwen3-30B-A3B, inverse interpolation places the balance point at 2.20 training nodes and 5.80 rollout nodes, between the discrete 2:6 and 3:5 allocations.
Both 2:6 and 3:5 reduce mean step time from 483\,s to 268\,s, a $1.80\times$ update-throughput speedup over the train-bound 1:7 allocation.
Although 2:6 matches 3:5 in step time, it remains train-bound: completed prompt groups accumulate in the data buffer, and training data staleness rises with $\Wmax$ to 11.4, 14.9, and 21.8.
At 3:5, the system is rollout-bound, so the data buffer remains empty and training data staleness stays low at 2.1--2.2 across all three $\Wmax$ settings.
Allocation 3:5 is therefore preferable, matching the throughput of 2:6 while maintaining lower staleness and avoiding the high-staleness region where 2:6 collapses under token-level loss in \Sec{sec:res_tolerance}.
As shown in the right panel of \Fig{fig:node_ratio}, enabling R3 under the default routing-metadata transport slows rollout generation and shifts the Qwen3-30B-A3B balance point from 2.20 to 1.03 training nodes, an effect we analyze alongside transport optimizations in \Sec{sec:r3} and \App{app:r3_transport}.
\App{app:decomposition} details the steady-state validation of Eq.~\eqref{eq:staleness_relation} and the pre-queue and in-queue decomposition across all 59 reasoning RL runs.
In train-bound runs away from the balance point with $\Wmax\ge 8$, buffer queueing accounts for 89--99.8\% of total staleness (and 79--85\% in the near-balanced train-bound 1:7 R3-enabled runs).

\begin{figure}[htbp]
  \centering
  \includegraphics[width=\textwidth]{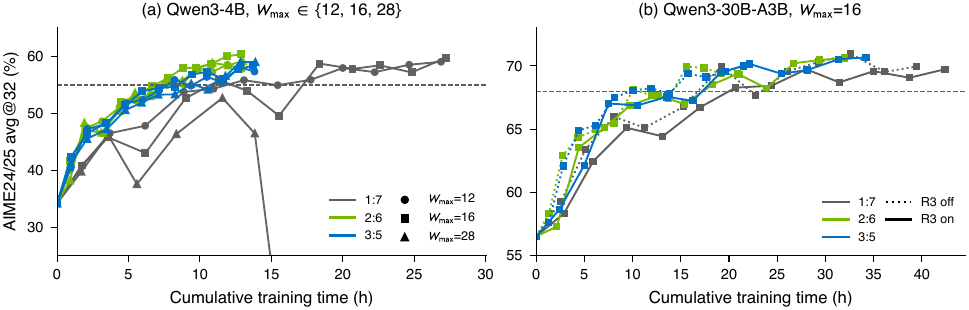}
  \caption{AIME24/25 avg@32 over cumulative training time under sample-level loss for (a) Qwen3-4B with $\Wmax\in\{12,16,28\}$ and (b) Qwen3-30B-A3B at $\Wmax=16$ (shown for clarity across R3 off/on; $\Wmax=12$ and $28$ exhibit similar wall-clock speedups).}
  \label{fig:wallclock}
\end{figure}

To separate steady-state update throughput ($dU/dt$) from end-to-end wall-clock progress ($dP/dt = (dP/dU)(dU/dt)$ in Eq.~\eqref{eq:dqdt}), \Fig{fig:wallclock} plots AIME accuracy over cumulative training time.
Across $\Wmax \in \{4, 8, 12, 16\}$ on Qwen3-4B, 2:6 completes 300 steps in 12.9--13.4\,h compared with 25.1--27.2\,h at 1:7, an end-to-end 300-step speedup of $1.94$--$2.11\times$ at matched $\Wmax$.
Measured by time to target accuracy, 2:6 reaches 55\% AIME in 7.7--7.9\,h (8.6\,h at $\Wmax=2$) compared with 11.4--15.2\,h at 1:7, a $1.47$--$1.92\times$ speedup across $\Wmax \in \{4, 8, 12, 16\}$.
Across $\Wmax \in \{12, 16, 28\}$ on Qwen3-30B-A3B without R3, 2:6 and 3:5 complete 300 steps in 21.1--22.2\,h compared with 37.7--39.4\,h at 1:7 ($1.70$--$1.87\times$ end-to-end speedup) and reach 68\% AIME in 10.0--12.4\,h compared with 19.2--22.7\,h at 1:7 ($1.81$--$2.24\times$ time-to-target speedup).
Across non-collapsed runs, the train:rollout node ratio therefore determines both end-to-end training time and wall-clock time to target downstream accuracy, while per-update variance ($dP/dU$) introduces greater run-to-run variability in time-to-target speedups than in steady-state step-time ratios.

\subsection{Effect of \texorpdfstring{$\Wmax$}{Wmax} Across Regimes}
\label{sec:cap_sweep}

\begin{figure}[htbp]
  \centering
  \includegraphics[width=0.80\textwidth]{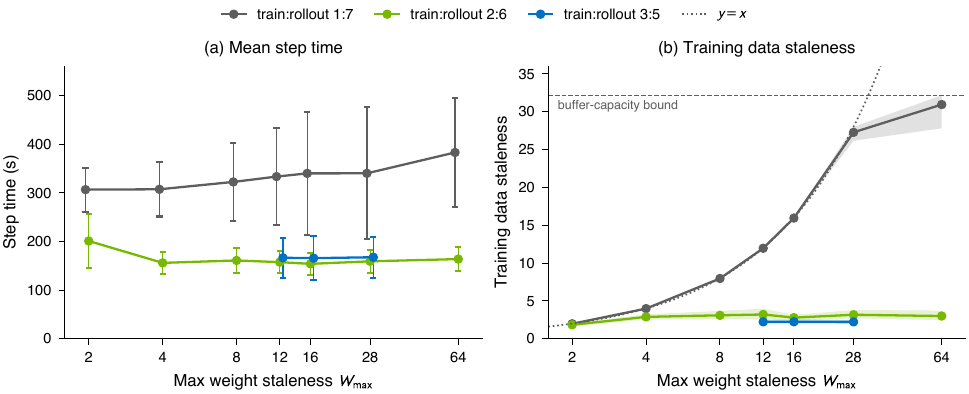}
  \caption{Mean step time and training data staleness on Qwen3-4B under sample-level loss across $\Wmax$ and train:rollout node ratios. Error bars denote $\pm 1$ standard deviation and shaded bands denote the p10--p90 range.}
  \label{fig:wmax}
\end{figure}

\begin{figure}[htbp]
  \centering
  \includegraphics[width=0.86\textwidth]{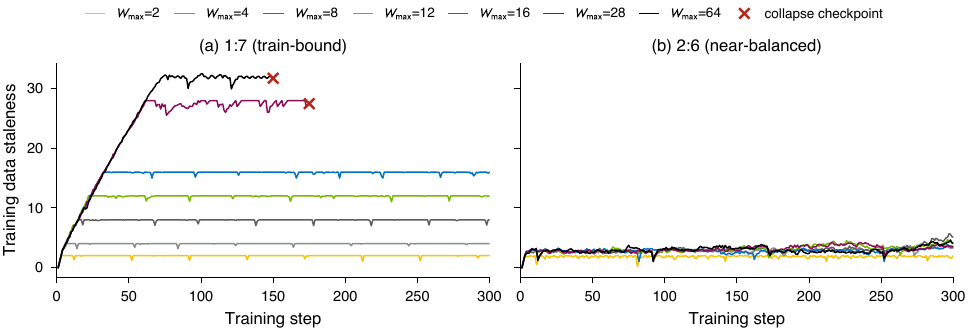}
  \caption{Per-step training data staleness on Qwen3-4B across $\Wmax$ at the 1:7 and 2:6 node ratios. Collapsed runs terminate at their collapse checkpoints.}
  \label{fig:staleness_traces}
\end{figure}

\Fig{fig:wmax} plots mean step time and training data staleness on Qwen3-4B under sample-level loss for $\Wmax$ from 2 to 64, and \Tab{tab:cap_sweep} in \App{app:per_run} reports the full sweep.
At the train-bound 1:7 allocation, the trainer bounds step time.
As shown in \Fig{fig:wmax}a, mean step time stays within 307--340\,s for $\Wmax\le 28$ and rises to 383\,s at $\Wmax=64$ due to higher batch-preparation overhead.
At 1:7, the rollout generation rate exceeds the trainer consumption rate, and completed prompt groups accumulate in the data buffer.
As shown in \Fig{fig:wmax}b and \Fig{fig:staleness_traces}, training data staleness rises to $\Wmax$ within the first 30--60 steps and saturates there across $\Wmax=2$--16.
At $\Wmax=28$ and 64, the data buffer reaches its capacity ($\Qmax = 5{,}760$ groups) and pauses rollout generation on approximately half of all steps, capping mean staleness at 27.3 and 31.0 before collapse.

At the rollout-bound 2:6 (near-balanced) and 3:5 allocations, both step time and staleness are invariant once $\Wmax$ exceeds the staleness of completed prompt groups.
Staleness stays at 2.8--3.2 for 2:6 across all $\Wmax\ge 4$ and at 2.2 for 3:5 across all tested $\Wmax$ values.
At 2:6, however, setting $\Wmax=2$ falls below the staleness of some completed groups in the data buffer, so 17\% of groups are discarded upon dequeue and returned for regeneration.
Although this lowers training data staleness to 1.8, discarding completed rollouts slows batch supply and increases mean step time by 28\% to 201\,s.
Once $\Wmax$ is high enough to avoid regeneration, raising it further yields no speedup in either regime, because step time remains bounded by rollout generation in rollout-bound runs and by training in train-bound runs.
As shown in \Fig{fig:staleness_traces}b, raising $\Wmax$ beyond this point in rollout-bound runs (including near-balanced 2:6) also leaves training data staleness unchanged, so tuning $\Wmax$ without knowing the bottleneck regime risks comparing configurations that actually train at the same staleness.
In contrast, \Fig{fig:staleness_traces}a and \Fig{fig:teaser}c show that tightening $\Wmax$ at the train-bound 1:7 allocation does not improve step time, but caps staleness and prevents collapse: runs with $\Wmax=2$--16 reach 56.1--59.8\% AIME, comparable to 57.8--60.4\% at 2:6.
Even so, relying solely on $\Wmax$ instead of balancing nodes leaves wall-clock time bottlenecked by the trainer, taking approximately $2\times$ longer to complete 300 steps than at 2:6, while wasting surplus rollout capacity.
At 1:7 with $\Wmax\le 16$, $\lambda/B$ reaches 1.6--1.8 on Qwen3-4B and 1.9--2.1 on Qwen3-30B-A3B without R3, discarding 37--52\% of dequeued groups for regeneration.
Capping $\Wmax$ also exposes training to an unknown, objective-specific instability region: at 1:7 on Qwen3-4B, $\Wmax=16$ stays stable under sample-level loss but collapses under token-level loss.
By contrast, the near-balanced 2:6 allocation keeps training data staleness low, maintaining stability across all $\Wmax=2$--64.

\section{Stability and Mismatch Analysis}
\label{sec:stability}

We examine how training data staleness affects training stability across loss aggregations, train--rollout mismatch under R3, collapse dynamics, and early online collapse detection across all 59 reasoning RL runs.
Full results for all individual runs are reported in Tables~\ref{tab:runs4b} and~\ref{tab:runs30b} in \App{app:per_run}.
We measure train--rollout mismatch via the unweighted token-mean absolute log-probability difference $|\log \pitrain - \log \murollout|$ (referred to as \emph{logprob diff}), alongside the mean and standard deviation of the signed difference $\log \pitrain - \log \murollout$.
To analyze training stability and collapse timing, we define four criteria.
A run is \emph{collapsed} (\emph{run-level collapse}) if its final AIME accuracy falls below the SFT initialization, and \emph{degraded} if its final AIME accuracy drops by at least 5 percentage points (pp) below its prior peak while remaining above the SFT initialization.
A run's \emph{collapse checkpoint} is the first downstream task evaluation at least 10\,pp below its prior peak.
Finally, across every 25-step interval $[m, m+25]$ between consecutive downstream task evaluations starting before any collapse checkpoint, a \emph{next-checkpoint accuracy drop} is an AIME decrease of at least 10\,pp (or 5\,pp) from step $m$ to $m+25$.
Across all 59 runs, exactly eight runs collapse, and none of the remaining 51 runs ever drops by 10\,pp or more from its prior peak.
In every collapsed run, the collapse checkpoint occurs within a single 25-step interval, matching that run's first $\ge 10$\,pp next-checkpoint accuracy drop.

\subsection{Staleness Tolerance Across Loss Aggregations}
\label{sec:res_tolerance}

\begin{figure}[htbp]
  \centering
  \includegraphics[width=0.82\textwidth]{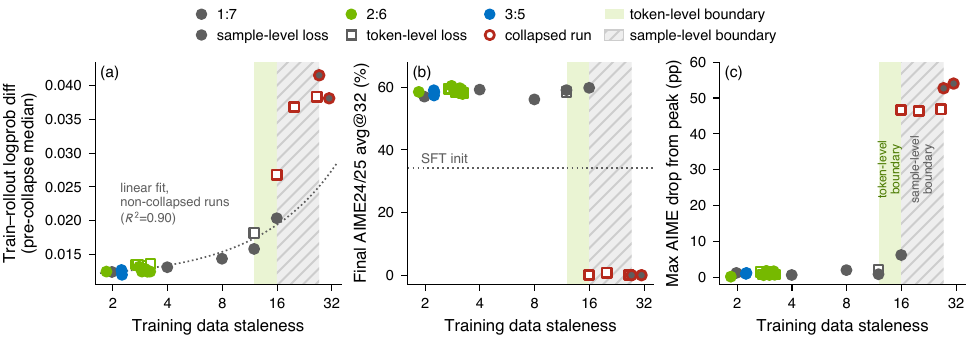}
  \caption{Training stability of Qwen3-4B under sample-level and token-level loss as a function of training data staleness, showing (a) median logprob diff, (b) final AIME accuracy, and (c) maximum AIME drop from peak. For collapsed runs, staleness and median logprob diff are computed up to the collapse checkpoint. Shaded bands indicate the stability transition for each loss aggregation.}
  \label{fig:tolerance}
\end{figure}

On Qwen3-4B, every collapse occurs at the train-bound 1:7 node ratio, where buffer queueing increases training data staleness up to $\Wmax$ or the buffer-capacity bound.
All 2:6 and 3:5 runs maintain training data staleness between 1.8 and 3.2 and complete all 300 steps without collapse under both sample-level and token-level loss across all tested $\Wmax$ settings.
\Fig{fig:tolerance} shows that staleness tolerance at 1:7 depends strongly on loss aggregation.
Under token-level loss, training remains stable at $\Wmax=12$ but collapses for all $\Wmax\ge 16$, where training data staleness is at least 15.9.
Under sample-level loss, training remains stable through $\Wmax=16$ and collapses only at $\Wmax=28$ and $\Wmax=64$, where training data staleness reaches 27.3 and 31.0.
At $\Wmax=16$, both runs operate at the same training data staleness of 15.9, yet the sample-level run reaches 59.8\% AIME accuracy while the token-level run collapses to 0.0\%.

As shown in \Fig{fig:tolerance}a and the per-step traces in Figures~\ref{fig:stab4b_token} and~\ref{fig:stab4b_sample} in \App{app:stab4b_traces}, the logprob diff increases smoothly with staleness prior to divergence.
Before divergence, the two loss aggregations exhibit nearly identical logprob diff at the same staleness, differing by at most 0.005 at $\Wmax=16$ and $\Wmax=28$.
The difference in response-length weighting in Eq.~\eqref{eq:loss_agg} is consistent with this tolerance gap.
At 1:7 and $\Wmax=16$ before collapse, truncated responses have nearly identical per-token mismatch to non-truncated responses (median ratio 0.97--1.01$\times$), yet account for 30\% of total loss weight under token-level loss compared with 19\% under sample-level loss.
Assigning greater weight to long responses may therefore contribute to the lower staleness tolerance of token-level loss.

\begin{figure}[htbp]
  \centering
  \includegraphics[width=0.92\textwidth]{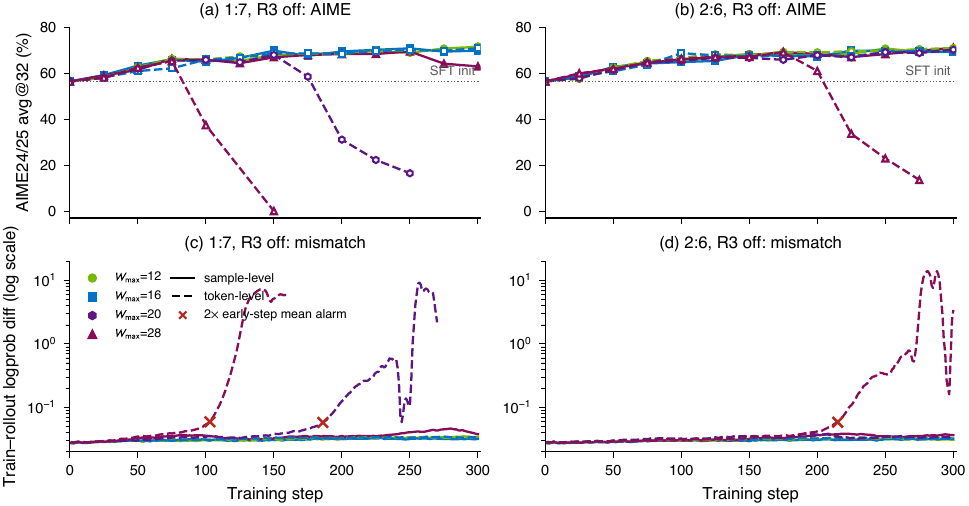}
  \caption{AIME accuracy (top) and logprob diff (bottom) on Qwen3-30B-A3B without R3 under sample-level and token-level loss at 1:7 and 2:6. Crosses mark where logprob diff first persistently exceeds $2\times$ each run's early-step mean (steps 11--30).}
  \label{fig:moe_loss}
\end{figure}

\Fig{fig:moe_loss} shows that sample-level loss also tolerates higher staleness than token-level loss on Qwen3-30B-A3B without R3, while the observed instability region for token-level loss shifts to higher staleness than on Qwen3-4B.
Under token-level loss, training remains stable up to a training data staleness of 17.5 (2:6, $\Wmax=20$), whereas all three runs above staleness 19 (1:7 at $\Wmax=20$ and 28, and 2:6 at $\Wmax=28$) collapse, with AIME accuracy falling from 65--69\% to 0--17\%.
Under sample-level loss, no Qwen3-30B-A3B run collapses even at training data staleness up to 27.6, and only the highest-staleness run (1:7, $\Wmax=28$) degrades by 6.5\,pp from its peak AIME accuracy.

Across all 59 runs, none of the 44 runs with training data staleness below 15 collapses, whereas eight of the 15 runs above 15 collapse, with the lowest pre-collapse staleness at 15.9.
On both models, sample-level loss tolerates higher staleness than token-level loss.
However, the exact instability region depends on the training configuration, as the policy shift per weight version varies with the learning rate, global batch size, model, and divergence from the initial SFT policy.

\subsection{Effect of R3 on Train--Rollout Mismatch}
\label{sec:r3}

\begin{figure}[htbp]
  \centering
  \includegraphics[width=\textwidth]{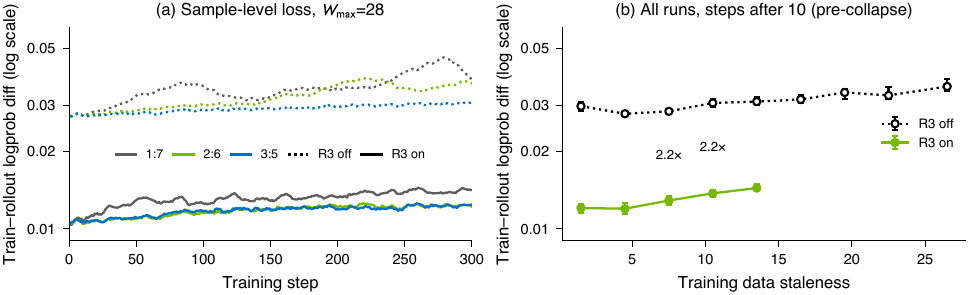}
  \caption{Train--rollout logprob diff on Qwen3-30B-A3B with and without R3, with (a) rolling mean for sample-level runs at $\Wmax=28$ and (b) median and interquartile range across pre-collapse steps grouped by staleness.}
  \label{fig:r3_floor}
\end{figure}

\Fig{fig:r3_floor} shows that enabling R3 substantially reduces train--rollout mismatch, consistent with a reduction in the routing-induced training--inference mismatch factor in Eq.~\eqref{eq:mismatch_decomp}.
Even during the first 10 steps, before buffer queueing accumulates staleness, R3 lowers the logprob diff by $2.56\times$.
As shown in \Fig{fig:r3_floor}b, a $2.2\times$ gap persists when comparing steps at the same training data staleness between 6 and 12.
By contrast, without R3, increasing staleness from below 3 to 24--28 raises the median logprob diff before collapse only from 0.030 to 0.036.

Despite this reduction in mismatch, R3 has no measurable effect on final AIME accuracy when both runs remain stable.
Across the 17 Qwen3-30B-A3B configurations tested with and without R3, 13 remain stable under both settings, and their final AIME accuracy differs by $-0.19$\,pp on average, with every difference lying within two paired standard errors (0.74--0.89\,pp).
In the remaining four high-staleness configurations, the R3-off runs collapse or degrade as noted in \Sec{sec:res_tolerance}, whereas the default miles-v0.1.2 implementation slows rollout generation to 41--66\% of the R3-off token throughput and shifts the train--rollout balance point from 2.20 to 1.03 training nodes, reducing staleness in the R3-enabled runs to 2.2--10.3.
Consequently, this bottleneck shift confounds the stability benefit of reduced routing mismatch with the effect of lower staleness.
Profiling attributes this slowdown to implementation overhead rather than an inherent algorithmic cost of R3: base64-encoded JSON routing metadata expands batch payloads past 33\,GB, saturating rollout HTTP connection pools and triggering trainer-side CPU thread contention.
As detailed in \App{app:r3_transport}, a binary \texttt{int16} wire format, partitioned HTTP pools, fast decoding, and single-threaded trainer preparation eliminate this rollout bottleneck in controlled 30-step H200 profiling, lowering rollout step time from 294.0\,s to 112.2\,s.

\subsection{Collapse Dynamics}
\label{sec:res_anatomy}

\begin{figure}[htbp]
  \centering
  \includegraphics[width=0.88\textwidth]{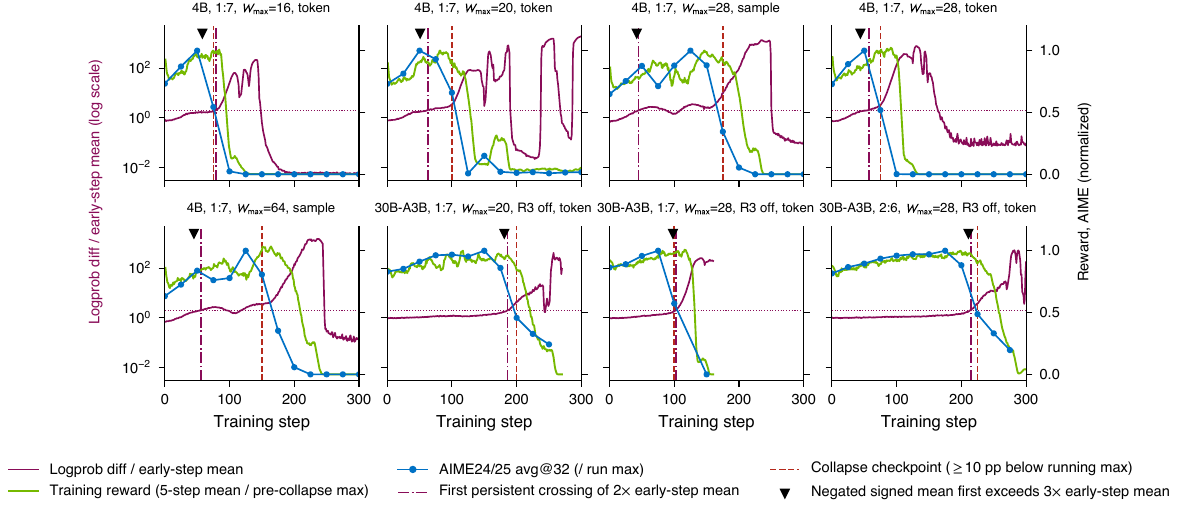}
  \caption{Collapse timelines across all eight collapsed runs, showing logprob diff divided by each run's steps 11--30 mean (left log axis), together with training reward and AIME accuracy scaled to their pre-collapse and full-run maxima (right axis).}
  \label{fig:anatomy}
\end{figure}

\Fig{fig:anatomy} reveals the same sequence across all eight collapsed runs: train--rollout mismatch rises first, downstream AIME accuracy drops next, and training reward declines substantially later.
Because initial mismatch differs across models and R3 settings (approximately 0.01 on Qwen3-4B compared with 0.03 on Qwen3-30B-A3B without R3), we normalize each run's mismatch signals by its own early-step mean over steps 11--30 to compare runs on a common scale.
Before AIME accuracy drops by at least 10\,pp, logprob diff already reaches $1.5$--$4.3\times$ its early-step mean, whereas training reward halves only 20--59 steps after the AIME drop.
During collapse, logprob diff increases by two to three orders of magnitude, and 96--100\% of responses reach the 16,384-token generation limit with near-zero reward in the final 10 steps, compared with 1--20\% before the AIME drop.

\begin{figure}[htbp]
  \centering
  \includegraphics[width=0.84\textwidth]{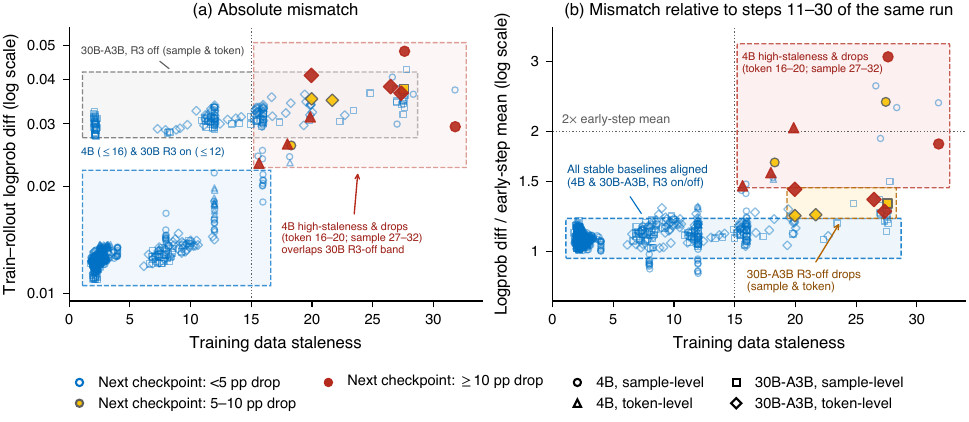}
  \caption{Staleness against (a) raw logprob diff and (b) logprob diff divided by each run's early-step mean (steps 11--30) across 25-step pre-checkpoint windows, colored by next-checkpoint AIME accuracy change.}
  \label{fig:diag_scatter}
\end{figure}

\begin{table}[htbp]
\caption{AUROC of online signals over the 25 steps preceding checkpoint $m$ for predicting a next-checkpoint AIME accuracy drop of at least 10\,pp or 5\,pp at checkpoint $m+25$. Early-step mean denotes each run's mean over steps 11--30.}
\label{tab:auroc}
\centering
\small
\begin{tabular}{lcccc}
\toprule
 & \multicolumn{2}{c}{All intervals} & \multicolumn{2}{c}{Staleness $\geq 15$} \\
\cmidrule(lr){2-3}\cmidrule(lr){4-5}
Online signal (steps $m{-}24$ to $m$) & $\geq 10$\,pp & $\geq 5$\,pp & $\geq 10$\,pp & $\geq 5$\,pp \\
\midrule
Mean training data staleness & 0.95 & 0.96 & 0.72 & 0.76 \\
$W_{\max}$ (configuration) & 0.80 & 0.81 & 0.71 & 0.75 \\
Mean logprob diff & 0.87 & 0.90 & 0.58 & 0.65 \\
Max logprob diff & 0.93 & 0.95 & 0.75 & 0.81 \\
Logprob diff / early-step mean & 0.98 & 0.98 & 0.90 & 0.90 \\
Std of signed diff & 0.85 & 0.88 & 0.54 & 0.61 \\
Std of signed diff / early-step mean & 0.98 & 0.97 & 0.89 & 0.86 \\
Negated signed mean & 0.86 & 0.89 & 0.55 & 0.62 \\
Negated signed mean / early-step mean & 0.98 & 0.97 & 0.90 & 0.87 \\
TIS clip fraction & 0.88 & 0.90 & 0.62 & 0.66 \\
Gradient norm & 0.73 & 0.64 & 0.76 & 0.67 \\
Training reward drop & 0.27 & 0.46 & 0.28 & 0.44 \\
Truncated-response fraction & 0.49 & 0.53 & 0.50 & 0.53 \\
\midrule
Events / non-events & 8 / 530 & 13 / 525 & 8 / 84 & 13 / 79 \\
\bottomrule
\end{tabular}

\end{table}

To test which online signal best anticipates an upcoming AIME drop without fixing a threshold, \Tab{tab:auroc} reports each signal's area under the ROC curve (AUROC) across all 538 pre-collapse 25-step checkpoint intervals $[m, m+25]$.
For each checkpoint $m$, the signal over the preceding 25 steps is used to rank whether AIME accuracy will drop by at least 10\,pp (or 5\,pp) at checkpoint $m+25$.
Across all 538 intervals, mean training data staleness achieves an AUROC of 0.95 simply because all 446 intervals below staleness 15 have zero collapses, allowing staleness to separate low-staleness runs from high-staleness runs.
Within the remaining 92 high-staleness intervals ($\ge 15$, comprising 84 non-collapsing and 8 collapsing intervals), however, staleness and $\Wmax$ fall to AUROCs of 0.72 and 0.71, and raw mean logprob diff drops to 0.58.

\Fig{fig:diag_scatter} illustrates why normalizing mismatch by each run's early-step mean restores separation in this high-staleness regime.
In \Fig{fig:diag_scatter}a, raw mismatch mixes collapsing and stable runs across models because stable Qwen3-30B-A3B R3-off intervals sit near 0.030--0.036, overlapping and sitting above collapsing Qwen3-4B intervals (0.023--0.031).
Dividing by each run's early-step mean in \Fig{fig:diag_scatter}b aligns all stable baselines near 1.0--1.2 and lifts impending drops above them.
Accordingly, early-step-normalized logprob diff, signed-diff standard deviation, and negated signed mean all retain AUROCs of 0.89--0.90 within the high-staleness regime, whereas training-reward decline yields an AUROC of 0.27--0.46, below random chance.
Run-level bootstrap confidence intervals for all signals are reported in \Fig{fig:auroc} in \App{app:diagnostics}.

To translate these AUROC rankings into concrete lead times, \Tab{tab:collapsed} in \App{app:diagnostics} summarizes simple in-sample three-consecutive-step threshold rules across the 59 runs.
A logprob diff exceeding $2\times$ its early-step mean detects all eight collapses with zero in-sample false positives among the 51 non-collapsed runs, preceding reward halving in every case by a median of 46.5 steps and preceding the collapse checkpoint in six of eight runs by a median of 16 steps across all eight collapses.
Similarly, the negated signed mean (the token mean of $-(\log \pitrain - \log \murollout)$) exceeding $3\times$ its early-step mean precedes the collapse checkpoint in all eight collapses by a median of 25 steps with zero in-sample false positives, whereas a per-step staleness threshold of 15 produces eight false positives.
In practice, alert thresholds should be calibrated per workload, as initial mismatch levels depend on the model, objective, and early-step queue dynamics.

\begin{figure}[htbp]
  \centering
  \includegraphics[width=\textwidth]{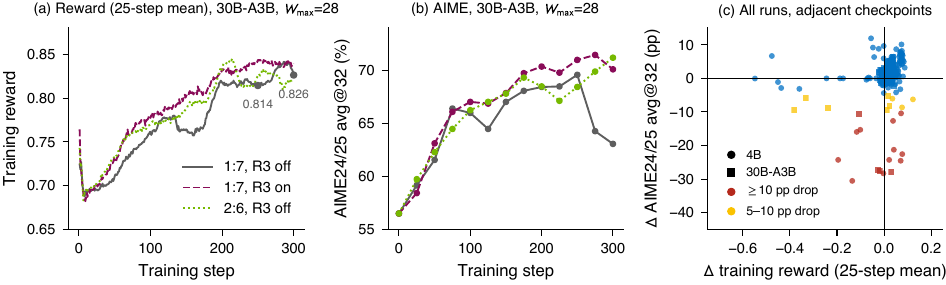}
  \caption{Training reward and AIME accuracy for (a, b) Qwen3-30B-A3B sample-level runs at $\Wmax=28$ and (c) AIME accuracy change against 25-step reward change across all adjacent checkpoint pairs.}
  \label{fig:reward_aime}
\end{figure}

Beyond sudden collapses, training reward also diverges from downstream accuracy during gradual degradation and across stable runs.
In \Fig{fig:reward_aime}a--b, the Qwen3-30B-A3B sample-level run at 1:7 and $\Wmax=28$ without R3 declines from 69.6\% AIME accuracy at step 250 to 63.1\% at step 300, even as its training reward increases from 0.814 to 0.826.
As shown in \Fig{fig:reward_aime}c, across all 638 adjacent checkpoint pairs, 15 intervals experience an AIME drop of at least 10\,pp.
In 7 of these 15 intervals, training reward increases despite the accuracy drop, and in 2 additional intervals it decreases by at most 0.02.
Even among non-collapsed runs that complete 300 steps, final training reward correlates weakly with final AIME accuracy, with Spearman $\rho = 0.11$ across the 31 Qwen3-30B-A3B runs and $\rho = 0.27$ across the 20 Qwen3-4B runs.
Periodic downstream task evaluation therefore remains necessary alongside online mismatch monitoring.

\section{Multi-Turn Agentic RL}
\label{sec:swe}

We next test whether the bottleneck regimes, data buffer queueing, and staleness--mismatch correlation observed in single-turn reasoning RL in Sections~\ref{sec:results} and~\ref{sec:stability} extend to multi-turn agentic RL under the setup in \Sec{sec:setup_swe}.
As Eq.~\eqref{eq:staleness_relation} indicates, agentic RL on software-engineering tasks differs from reasoning RL primarily in the concurrency-to-batch ratio $C/B$.
Multi-turn trajectories interleave inference with sandbox tool execution and exhibit substantial completion-time variance, with long-tail trajectories requiring over an hour.
Because these 60-step runs omit downstream task evaluation and remain below $\Wmax=32$, this section validates throughput, queueing, and mismatch dynamics rather than downstream stability.

\begin{figure}[htbp]
  \centering
  \includegraphics[width=0.95\textwidth]{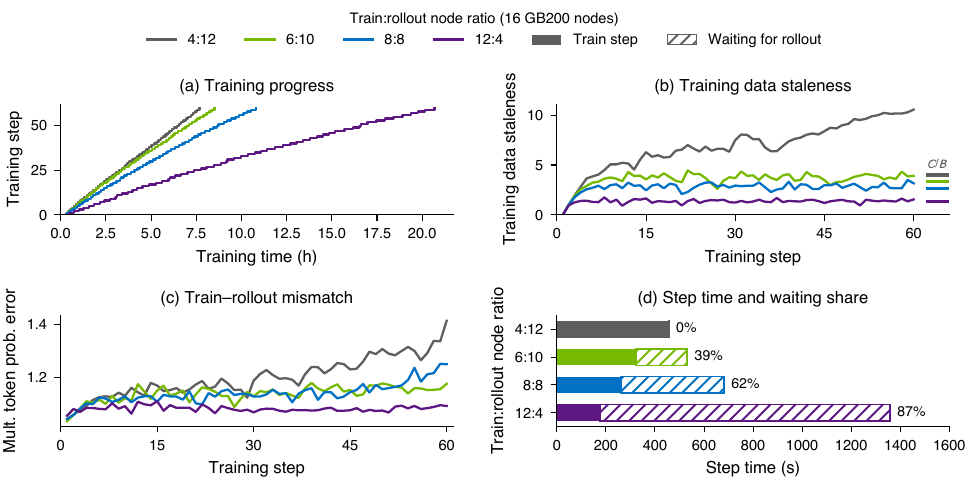}
  \caption{Agentic RL experiments across the 4:12, 6:10, 8:8, and 12:4 node ratios, showing (a) optimizer steps over training time, (b) per-step training data staleness (right-margin markers indicate $C/B$), (c) train--rollout mismatch, and (d) steady-state step-time breakdown.}
  \label{fig:swe}
\end{figure}

\begin{figure}[htbp]
  \centering
  \includegraphics[width=\textwidth]{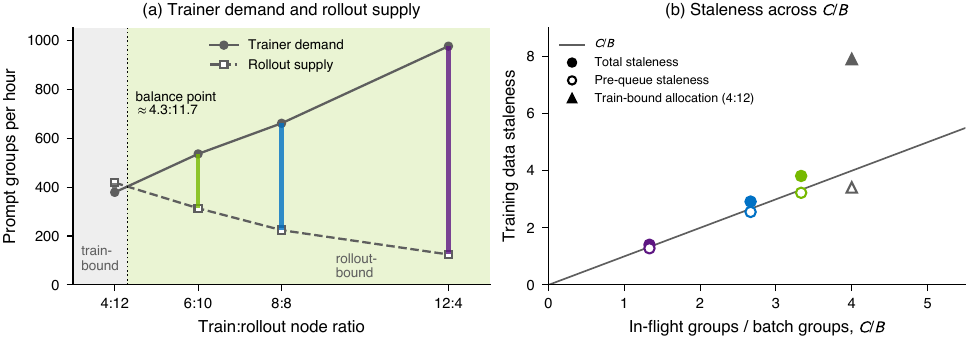}
  \caption{Agentic RL balance point and staleness across $C/B$, showing (a) trainer demand and rollout supply in groups per hour across node ratios and (b) measured total and pre-queue staleness as a function of $C/B$.}
  \label{fig:swe_balance}
\end{figure}

\Fig{fig:swe} and \Tab{tab:swe} in \App{app:agentic_setup} report update throughput, trainer idle time, and training data staleness across the four agentic RL node ratios.
The 4:12 allocation is train-bound, with zero trainer idle time and the highest update throughput at 7.8 steps/h.
At 6:10, 8:8, and 12:4, the system is rollout-bound, reducing update throughput to 6.9, 5.2, and 2.6 steps/h while increasing trainer idle time.
As shown in \Fig{fig:swe_balance}a, linear interpolation of the demand--supply gap between 4:12 and 6:10 places the balance point at approximately 4.3 training nodes and 11.7 rollout nodes.
At the train-bound 4:12 allocation, rollout supply exceeds trainer demand, causing completed prompt groups to accumulate in the data buffer and raising in-queue staleness from 2.9 at step 17 to 7.5 at step 60.
In contrast, the rollout-bound allocations maintain stable staleness and limit in-queue waiting to 0.13--0.59 weight versions.
Because $C = 16 \times \Nroll$ increases with the number of rollout nodes, empty-buffer staleness rises with $\Nroll$ as indicated by Eq.~\eqref{eq:staleness_relation}.
\Fig{fig:swe_balance}b compares measured pre-queue staleness against the analytical pre-queue term $C/B$ from Eq.~\eqref{eq:staleness_relation} across the rollout-bound allocations ($B=48$, $C\in\{160,128,64\}$): the measured values of 3.23, 2.56, and 1.28 closely match the analytical values of 3.33, 2.67, and 1.33.
Total staleness exceeds $C/B$ by 0.08--0.49 in rollout-bound agentic RL compared with $h \approx 0.84$ in reasoning RL, reflecting residual in-queue waiting and different weight-version recording conventions between NeMo-RL and miles, as detailed in Appendices~\ref{app:staleness_defs} and~\ref{app:decomposition}.
Across the four agentic RL allocations, $C/B$ spans 1.33--4.00 compared with 1.33 in reasoning RL, so the rollout-bound allocation nearest the balance point (6:10) still incurs a training data staleness of 3--4 despite a nearly empty data buffer.

Train--rollout mismatch, measured in NeMo-RL as the token-mean probability error $\exp|\log \pitrain - \log \murollout|$, is lowest at 12:4 and highest at the train-bound 4:12 allocation, where it exceeds 1.4 by step 60 as buffer queueing grows.
Across all four node ratios, per-step staleness and train--rollout probability error exhibit a Spearman rank correlation of $\rho=0.85$.
Near the balance point, selecting the rollout-bound 6:10 allocation over 4:12 trades 11\% lower update throughput for stable staleness.
In long-horizon agentic RL, whether a mildly train-bound allocation such as 4:12 remains stable depends on the staleness tolerance of the workload and training objective.
When that tolerance is unknown, choosing the rollout-bound 6:10 allocation offers more predictable staleness control.

\section{Practical Guide for Async RL}
\label{sec:recipe}

Based on our analytical formulation and empirical findings, we summarize a six-step procedure for configuring disaggregated Async RL under a fixed cluster budget.

\begin{enumerate}
  \item \textbf{Fix the runtime configuration.} Before selecting the node ratio, tune system settings to minimize train step time and rollout step time, including training and rollout parallelism, requests per rollout engine, speculative decoding, and low-precision execution (accounting for potential effects on training stability).
  \item \textbf{Estimate the balance point with short profiling runs.} Run short profiling runs across multiple train:rollout node ratios to identify the balance point where rollout generation matches trainer consumption, as illustrated in \App{app:parallelism_system}.
  \item \textbf{Select the train:rollout node ratio.} When two adjacent integer allocations lie close to the balance point, select the side (train-bound or rollout-bound) with the shorter step time, favoring the rollout-bound side when step times are comparable to avoid data buffer accumulation.
  \item \textbf{Set $\boldsymbol{\Wmax}$ to balance staleness and regeneration.} Estimate the empty-buffer staleness $h + C/B$ from a short rollout-bound profiling run in Step~2. Set $\Wmax$ slightly above $h + C/B$ to tolerate variance in rollout completion times without triggering unnecessary regeneration. If training requires a lower train--rollout logprob diff to remain stable, tighten $\Wmax$ accordingly.
  \item \textbf{Account for runtime overhead when adding stabilization techniques.} Sample-level loss aggregation improves staleness tolerance without adding runtime overhead. By contrast, mechanisms such as R3 can introduce substantial overhead depending on the implementation and shift the train--rollout balance point. If such methods are newly enabled to reduce train--rollout logprob diff, return to Step~2 and re-estimate the balance point.
  \item \textbf{Monitor train--rollout mismatch and downstream accuracy.} Track the train--rollout logprob diff relative to its early-step mean to detect instability ahead of training-reward decline, alongside periodic downstream task evaluation.
\end{enumerate}

\section{Discussion}
\label{sec:discussion}

In multi-turn agentic RL, balancing throughput and training data staleness is more challenging than in single-turn reasoning RL: long, high-variance trajectories require higher in-flight concurrency $C$ to avoid trainer starvation, which raises empty-buffer staleness $h + C/B$ in Eq.~\eqref{eq:staleness_relation}.
Preserving throughput without discarding completed rollouts therefore requires setting $\Wmax$ above $h + C/B$, exposing training to higher staleness.
Under such high-staleness conditions, staleness-tolerant loss aggregation and off-policy corrections such as score centering~\citep{marek2026scorecentering} are promising directions.
However, stabilization mechanisms such as R3 can introduce additional runtime overhead that shifts the train--rollout balance point and increases end-to-end step time.
Jointly designing low-overhead stabilization algorithms and balanced node allocations therefore remains an important direction for future work.

Even after an initial node allocation is selected, rollout step time remains sensitive to response-length drift during training, which can shift the balance point over time.
Under batch schedulers such as Slurm or PBS, adapting the node ratio requires halting the job, checkpointing both model parameters and data buffer state to preserve queue occupancy and staleness history, and resuming under a revised allocation.
On elastic orchestration platforms such as Kubernetes, dynamic reallocation of GPU nodes between training and rollout~\citep{zhong2025streamrl} could track balance-point drift without job restarts, provided that online weight migration and data buffer state transfer are supported.

\section{Conclusion}
\label{sec:conclusion}

We studied how the train:rollout node ratio and the maximum weight staleness $\Wmax$ determine throughput, training data staleness, and training stability in disaggregated Async RL.
Across both single-turn reasoning RL and multi-turn agentic RL, our steady-state formulation and empirical results show that the node ratio, rather than $\Wmax$, controls whether the system operates in a train-bound regime with data buffer accumulation or a rollout-bound regime where staleness stays near $h + C/B$.
Aligning node allocation with the balance point substantially accelerates end-to-end training and time to target accuracy under a fixed cluster budget while keeping staleness low, whereas relying on $\Wmax$ at a train-bound allocation leaves throughput trainer-limited and risks instability when relaxed.
Our stability analysis further shows that staleness tolerance depends strongly on loss aggregation, that runtime mechanisms such as R3 can couple mismatch reduction with bottleneck shifts, and that early-step-normalized train--rollout mismatch provides an early indicator of collapse ahead of training-reward decline.
Together, these results suggest a principled workflow for configuring disaggregated Async RL systems by fixing runtime settings and balancing node allocation first, setting $\Wmax$ as an upper bound on staleness, and pairing normalized mismatch monitoring with periodic downstream task evaluation.

\clearpage
\bibliography{references}
\bibliographystyle{plainnat}

\clearpage
\appendix
\section{Staleness Definitions and Control Mechanisms}
\label{app:staleness_defs}

Training data staleness has no single standardized definition across RL frameworks.
Definitions vary along the \emph{reference point} at which the generating weight version is recorded and the \emph{granularity} at which staleness is aggregated (prompt group, trajectory, or token span).
Each time the trainer broadcasts updated weights to the rollout engines, the weight version increments by one, and the reference version $v_{\text{cur}}$ at batch dequeue equals the latest broadcast version.
With one optimizer step and one weight broadcast per rollout batch, $v_{\text{cur}}$ advances by one per step.
\Tab{tab:staleness_defs} lists the group-level definitions logged by miles.

\begin{table}[htbp]
\caption{Group-level definitions of training data staleness in miles, where a group consists of $G$ responses to a single prompt. We report \texttt{first-prefill}.}
\label{tab:staleness_defs}
\centering
\small
\begin{tabular}{>{\raggedright\arraybackslash}p{2.6cm}p{4.6cm}>{\raggedright\arraybackslash}p{8.0cm}}
\toprule
Definition & Group staleness & Reference version and scope \\
\midrule
\texttt{first-prefill} (ours) & $v_{\text{cur}} - \min_{i} v^{(i)}_{\text{first-prefill}}$ & Version at the first prefill of each response, capturing both generation and buffer waiting (pre-queue $+$ in-queue). \\
\texttt{submission} & $v_{\text{cur}} - \min_{i} v^{(i)}_{\text{submit}}$ & Version at request submission, additionally counting engine-side queueing before prefill. \\
\texttt{oldest} & $v_{\text{cur}} - \min_{\text{span}} v_{\text{span}}$ & Oldest version across all generated token spans of the group. \\
\texttt{newest} & $v_{\text{cur}} - \max_{\text{span}} v_{\text{span}}$ & Newest version across all generated token spans of the group, yielding lower staleness than \texttt{oldest} under mid-generation weight updates. \\
\texttt{token-mean} & $v_{\text{cur}} - \sum_j L_j v_j / \sum_j L_j$ & Token-length-weighted mean weight version across spans. \\
\texttt{ready} & $v_{\text{cur}} - \min_{i} v^{(i)}_{\text{ready}}$ & Version upon completion of generation and scoring, capturing in-queue staleness only. \\
\bottomrule
\end{tabular}
\end{table}

\subsection{Reference Point}
\label{app:staleness_refpoint}

Under the pre-queue and in-queue decomposition, \texttt{first-prefill} and \texttt{submission} capture both generation and buffer waiting, while \texttt{ready} captures in-queue waiting alone.
As a result, the same trajectory can register a staleness of 4 under one convention and 1 under another.
NeMo-RL, used in our agentic RL experiments, records the weight version at prompt dispatch rather than at first prefill.
This difference in reference point shifts the constant offset $h$ in Eq.~\eqref{eq:staleness_relation} without altering the dependence on in-flight concurrency or queue occupancy.

\subsection{Granularity}
\label{app:staleness_granularity}

Group-level definitions assign a single scalar to each prompt group for both $\Wmax$ filtering and batch averaging.
Policy weights can change mid-generation, as in systems with in-flight weight updates or multi-turn agentic loops.
Token-span definitions record the weight version per span, distinguishing, for example, tokens produced under $v_{\text{cur}}-7$ from those produced under $v_{\text{cur}}-6$.
In our reasoning RL runs, generation pauses in place during weight broadcast and resumes under updated weights, allowing a single response to span multiple weight versions.
Across all 59 runs, the per-run mean fraction of mixed-version responses in a consumed batch ranges from 1.6\% to 43\% (median 17\%).
Recording the earliest generating version establishes \texttt{first-prefill} as an upper bound on the span-level staleness of such responses.

\subsection{Control Mechanisms}
\label{app:staleness_control}

Async RL systems regulate staleness at four runtime control points.
At admission and dequeue boundaries, $\Wmax$ bounds the weight-version gap either by throttling generation at request submission (as in AReaL) or by returning stale prompt groups for regeneration upon dequeue (as in miles).
Bounded data buffer capacities exert backpressure on rollout engines, while in-flight concurrency limits constrain the pre-queue term $C/B$.
Partial rollout with a replay buffer pauses unfinished trajectories and resumes them under updated weights (as in Kimi k1.5).
Alongside these runtime controls, operating the train:rollout node ratio on the rollout-bound side of the balance point keeps the data buffer nearly empty and limits in-queue staleness without relying on $\Wmax$ filtering.

\FloatBarrier
\section{Reasoning RL Experimental Setup}
\label{app:setup}

This appendix details the hardware, datasets, SFT initialization, hyperparameters, and evaluation settings for reasoning RL.

\subsection{Hardware and Software}
\label{app:hardware}

Each reasoning RL run uses eight Slurm nodes (four NVIDIA GB300 GPUs per node) running miles with Megatron-LM as the training backend and SGLang as the rollout engine (\Tab{tab:software}).
Long training jobs are partitioned into 4\,h (Qwen3-4B) or 32\,h (Qwen3-30B-A3B) Slurm segments, each resuming from a checkpoint and appending to a single experiment log.

\begin{table}[htbp]
\caption{Hardware and software stack for reasoning RL and agentic RL.}
\label{tab:software}
\centering
\small
\begin{tabular}{@{}>{\raggedright\arraybackslash}p{0.14\linewidth}>{\raggedright\arraybackslash}p{0.30\linewidth}>{\raggedright\arraybackslash}p{0.50\linewidth}@{}}
\toprule
Workload & Hardware & Software \\
\midrule
Reasoning RL & 8 nodes $\times$ 4 NVIDIA GB300 & miles-v0.1.2 (Megatron-LM training backend, SGLang rollout engines) with \texttt{first-prefill} version tracking \\
Agentic RL & 16 nodes $\times$ 4 NVIDIA GB200 & NeMo-RL with NeMo Gym, Megatron-Core training backend, vLLM rollout engines; OpenCode agent \\
\bottomrule
\end{tabular}

\end{table}

\subsection{Datasets and SFT Initialization}
\label{app:data}

\Tab{tab:datasets} details the training datasets and preprocessing across phases, and \Tab{tab:sft_hparams} lists the SFT hyperparameters used to train the initial reasoning RL policies.
For reasoning RL, offline difficulty filtering over DAPO-Math retains 13,408 prompts for Qwen3-4B and 10,430 prompts for Qwen3-30B-A3B; 300 steps at 192 prompts per step correspond to 4.3 and 5.5 dataset passes, respectively.
Prompts are shuffled and formatted with each model's chat template, and the DeepScaleR rule-based binary verifier scores each response.

\begin{table}[htbp]
\caption{Training datasets and preprocessing across SFT, reasoning RL, and agentic RL.}
\label{tab:datasets}
\centering
\small
\begin{tabular}{@{}>{\raggedright\arraybackslash}p{0.16\linewidth}>{\raggedright\arraybackslash}p{0.31\linewidth}>{\raggedright\arraybackslash}p{0.47\linewidth}@{}}
\toprule
Phase & Dataset source & Composition and preprocessing \\
\midrule
Reasoning SFT & \texttt{tokyotech-llm/\allowbreak Swallow-Nemotron-\allowbreak Post-Training-\allowbreak Dataset-v1} (English GPT-OSS-120B subset) & Math:code:STEM $= 2{:}2{:}1$; sequences $>32{,}768$ tokens excluded without truncation; offline packing to 32,768 tokens. \\
\midrule
Reasoning RL & DAPO-Math (17,398 prompts unfiltered) & Per-model offline difficulty filtering using each SFT checkpoint (16 samples/prompt, temperature 1.0, top-$p$ 1.0, max 16,384 tokens, DeepScaleR verifier; keep 1--15 correct): 13,408 prompts (Qwen3-4B) and 10,430 prompts (Qwen3-30B-A3B). \\
\midrule
Agentic RL & Internal dataset, 11,589 tasks & Pre-shuffled once, and 60 steps of 48 prompts use 2,880 tasks (under one pass); sandboxed repository tasks scored by a final repository-state verifier. \\
\bottomrule
\end{tabular}

\end{table}

\begin{table}[htbp]
\caption{Reasoning SFT settings used to produce Qwen3-4B-SFT and Qwen3-30B-A3B-SFT.}
\label{tab:sft_hparams}
\centering
\small
\begin{tabular}{@{}>{\raggedright\arraybackslash}p{0.26\linewidth}>{\raggedright\arraybackslash}p{0.68\linewidth}@{}}
\toprule
Setting & Value \\
\midrule
Base models & Qwen3-4B-Base, Qwen3-30B-A3B-Base \\
Sequence / Batch / Iterations & Max sequence length 32,768 (packed), global batch size 128, micro-batch size 1, 4,000 iterations \\
Learning rate / Schedule & Cosine decay from $2\times 10^{-5}$ to $2\times 10^{-6}$ with 400-iteration linear warmup \\
Optimizer / Loss & Full-parameter SFT, AdamW ($\beta=(0.9, 0.95)$, weight decay 0.1, gradient clip 1.0), answer-only cross-entropy \\
Parallelism (TP/PP/CP/EP) & Qwen3-4B: 2/1/1/1; Qwen3-30B-A3B: 4/2/2/4 (sequence parallelism enabled) \\
\bottomrule
\end{tabular}

\end{table}

\subsection{Hyperparameters and Asynchronous Runtime}
\label{app:hparams}

\Tab{tab:math_hparams} and \Tab{tab:math_async} detail the reasoning RL optimization hyperparameters and asynchronous runtime configuration.
Using each rollout batch for a single optimizer step eliminates old-policy log-probability recomputation in the trainer.
All remaining settings are identical across the sample-level and token-level objectives in Eq.~\eqref{eq:loss_agg}, and every run of a given model starts from the same SFT checkpoint.

\begin{table}[htbp]
\caption{Reasoning RL objective, optimization, and sampling hyperparameters.}
\label{tab:math_hparams}
\centering
\small
\begin{tabular}{@{}>{\raggedright\arraybackslash}p{0.26\linewidth}>{\raggedright\arraybackslash}p{0.68\linewidth}@{}}
\toprule
Setting & Value \\
\midrule
Reward & DeepScaleR rule-based binary verifier \\
Rollout batch / Length & 192 prompts $\times$ 16 responses $= 3{,}072$ samples; 1 optimizer step per batch; 300 steps (some Qwen3-30B-A3B token-level runs end earlier, \Tab{tab:runs30b}) \\
Sampling & Temperature 1.0, top-$p$ 1.0; max response 16,384 tokens; max context 32,768 tokens \\
Advantage & Group-normalized (GRPO); no KL or entropy term \\
Policy loss & Clipped surrogate, $\epsilon_{\mathrm{low}}=0.2$, $\epsilon_{\mathrm{high}}=0.28$ (inactive under 1 step/batch) \\
Train--rollout correction & Token-level TIS, weight $\min(\pitrain/\murollout,\,2)$ \\
Loss aggregation & Sample-level or token-level \\
Optimizer & AdamW, $\beta=(0.9, 0.98)$, weight decay 0.1, constant LR $10^{-6}$ \\
Precision / Memory & BF16; FP32 gradient all-reduce; full activation recomputation \\
\bottomrule
\end{tabular}

\end{table}

\begin{table}[htbp]
\caption{Reasoning RL asynchronous runtime, data buffer, and staleness settings.}
\label{tab:math_async}
\centering
\small
\begin{tabular}{@{}>{\raggedright\arraybackslash}p{0.26\linewidth}>{\raggedright\arraybackslash}p{0.68\linewidth}@{}}
\toprule
Setting & Value \\
\midrule
Async runtime & Fully disaggregated; FIFO data buffer (capacity 5,760 groups); up to $C=256$ groups (4,096 samples) in flight \\
Staleness definition & \texttt{first-prefill} weight version (group minimum) \\
Staleness control & Groups exceeding $\Wmax$ at batch dequeue are returned for regeneration \\
Max weight staleness $\Wmax$ & Qwen3-4B: 2, 4, 8, 12, 16, 20, 28, 64; Qwen3-30B-A3B: 12, 16, 20, 28 \\
Persistence / Checkpoints & Data buffer saved and restored on resume; model checkpoints every 10 steps, Hugging Face export every 25 steps \\
Seeds & One training/rollout seed pair per condition (training 1234, rollout 42) \\
\bottomrule
\end{tabular}

\end{table}

\subsection{Evaluation Settings}
\label{app:eval}

\Tab{tab:eval_protocol} lists the offline evaluation settings used across all reasoning RL runs.

\begin{table}[htbp]
\caption{Offline evaluation settings for reasoning RL checkpoints.}
\label{tab:eval_protocol}
\centering
\small
\begin{tabular}{@{}>{\raggedright\arraybackslash}p{0.26\linewidth}>{\raggedright\arraybackslash}p{0.68\linewidth}@{}}
\toprule
Setting & Value \\
\midrule
Benchmarks & AIME 2024 (30 problems) and AIME 2025 (30 problems) \\
Prompt format & Single user turn requesting step-by-step reasoning with the final answer in \verb|\boxed{}| \\
Decoding & Temperature 1.0, top-$p$ 1.0, max 16,384 new tokens, 32 seeds (0--31) per problem \\
Evaluation engine & Offline SGLang server in deterministic mode \\
Scoring / Metric & DeepScaleR verifier; mean of AIME 2024 and AIME 2025 avg@32 \\
Evaluated checkpoints & Step 0 (SFT initialization) and every 25 steps through step 300 \\
\bottomrule
\end{tabular}

\end{table}

\FloatBarrier
\section{Parallelism Configuration and Framework Extensions}
\label{app:parallelism_system}

\subsection{Training and Rollout Parallelism}
\label{app:parallelism}

\Tab{tab:parallelism} lists the fixed training and rollout parallelism configurations used across all 300-step reasoning RL node ratios.
Each training replica and rollout engine fits within a single four-GPU node, so we hold intra-node parallelism fixed across node ratios and scale only the number of data-parallel replicas and rollout engines.
For Qwen3-4B, all 300-step runs use a TP2/CP2/EP1 trainer with single-GPU SGLang engines (TP1).
For Qwen3-30B-A3B, all 300-step runs use a TP1/CP1/EP4 trainer with four-GPU SGLang engines (TP4) for both R3-off and R3-on configurations.
Although our Qwen3-4B sweep used TP2/CP2/EP1, TP1/CP1 reduces forward + backward time by approximately 30\%.
Consistent with Step~1 of \Sec{sec:recipe}, Qwen3-4B should therefore be configured with TP1/CP1 in future experiments to minimize train step time before balancing node allocations.
Using a faster trainer shifts the balance point toward fewer training nodes without altering the train-bound and rollout-bound regime behavior analyzed in this paper.

\begin{table}[htbp]
\caption{Training and rollout parallelism across 300-step reasoning RL runs on 8 nodes $\times$ 4 GB300 GPUs.}
\label{tab:parallelism}
\centering
\small
\adjustbox{max width=\textwidth}{\begin{tabular}{@{}llclrrll@{}}
\toprule
Model & Ratio & Train / rollout GPUs & Trainer & DP & Expert DP & Engines & R3 \\
\midrule
Qwen3-4B & 1:7 & 4 / 28 & TP2 CP2 EP1 & 1 & -- & 28 $\times$ TP1 & -- \\
 & 2:6 & 8 / 24 & TP2 CP2 EP1 & 2 & -- & 24 $\times$ TP1 & -- \\
 & 3:5 & 12 / 20 & TP2 CP2 EP1 & 3 & -- & 20 $\times$ TP1 & -- \\
\midrule
Qwen3-30B-A3B & 1:7 & 4 / 28 & TP1 CP1 EP4 & 4 & 1 & 7 $\times$ TP4 & on / off \\
 & 2:6 & 8 / 24 & TP1 CP1 EP4 & 8 & 2 & 6 $\times$ TP4 & on / off \\
 & 3:5 & 12 / 20 & TP1 CP1 EP4 & 12 & 3 & 5 $\times$ TP4 & on / off \\
\bottomrule
\end{tabular}
}
\end{table}

\subsection{Framework Extensions}
\label{app:miles_extensions}

Performing controlled staleness and bottleneck measurements across multi-segment Slurm runs required four extensions to miles-v0.1.2 and its SGLang rollout integration:
\begin{itemize}
  \item \textbf{First-prefill weight-version tracking.} We extended SGLang and miles sample metadata to record the engine weight version at initial prefill (\texttt{first-prefill}) alongside submission-time and ready-time versions. Recording both first-prefill and ready-time versions enables an exact decomposition of total group staleness into pre-queue and in-queue components, as detailed in \App{app:staleness_defs}.
  \item \textbf{Staleness and arrival-rate telemetry.} We logged the group-level staleness distribution along with counters for data buffer occupancy and stale groups returned for regeneration. We also instrumented producer-side arrival rates by recording eligible groups, response tokens, window duration, and capacity-backpressured enqueue operations. Without producer backpressure, these counters yield end-to-end rollout step time independent of trainer idle time.
  \item \textbf{Checkpoint-consistent data buffer persistence.} We enabled checkpoint-consistent \texttt{ReplayDataBuffer} persistence and asynchronous buffer restoration across all 59 reasoning RL runs so that empty-buffer segment restarts do not reset in-queue staleness to zero. For R3-enabled Qwen3-30B-A3B runs, we overrode the default setting that disables buffer persistence under R3 and serialized per-token expert-routing arrays with a lossless \texttt{uint8} codec, preserving queue depth and staleness history across segment boundaries.
  \item \textbf{Decoupled offline evaluation.} We disabled in-training evaluation and exported Hugging Face checkpoints every 25 steps, allowing offline evaluation jobs to run on dedicated GPU nodes without contending with rollout engines or perturbing staleness.
\end{itemize}

In addition, on Qwen3-30B-A3B we configured SGLang to use the Triton MoE runner backend because the default MoE kernel on GB300 bypasses the top-$k$ expert-routing capture required by R3.
Transport optimizations that substantially reduce the default R3 serialization overhead in miles-v0.1.2 are detailed in \App{app:r3_transport}.

\FloatBarrier
\section{Agentic RL Experimental Setup}
\label{app:agentic_setup}

\Tab{tab:swe_setup} and \Tab{tab:swe_parallelism} detail the agentic RL hyperparameters and cluster parallelism across all four node ratios.
The 11,589 training instances are drawn from an internal dataset of sandboxed repository tasks.
NeMo-RL records the weight version at prompt dispatch and logs pre-queue and in-queue staleness separately.
Each allocation was interrupted and resumed from its latest checkpoint two to four times; reported training time includes only retained steps, excluding scheduler queueing time, discarded uncheckpointed work, and the two buffer-refill steps after each restart.
The post-warmup measurement window starts once the first cohort of trajectories reaches the 7,200\,s agent time budget (step 17 for 4:12 and 6:10, step 14 for 8:8, and step 8 for 12:4).
In \Tab{tab:swe}, training data staleness is averaged over each allocation's post-warmup measurement window, and probability error and masked rows are averaged over steps 17--60.

\begin{table}[htbp]
\caption{Model, agent, optimization, and asynchronous runtime hyperparameters for agentic RL.}
\label{tab:swe_setup}
\centering
\small
\begin{tabular}{@{}>{\raggedright\arraybackslash}p{0.26\linewidth}>{\raggedright\arraybackslash}p{0.68\linewidth}@{}}
\toprule
Setting & Value \\
\midrule
Model & Nemotron-3.5-Lightning-30B-A3B (post-trained model, hybrid Mamba--Transformer MoE) \\
Agent / Sandbox & OpenCode agent in network-isolated sandboxes; 7,200\,s agent budget \\
Context window & 196,608 tokens; each model call may use the remaining context \\
Batch / Length & 48 prompts $\times$ 16 rollouts $= 768$ rollouts/step; 60 steps per allocation \\
Advantage & Leave-one-out baseline with standard-deviation normalization \\
Policy loss & Clipped IS-weight loss ($\epsilon_{\text{low}}=1.0$, $\epsilon_{\text{high}}=5.0$); token-level loss; no KL term \\
Train--rollout correction & Token-level TIS, weight $\min(\pitrain/\murollout,\,6)$; score centering over the top-32 sampled log-probabilities \\
Masking & Overlong filtering; sequence probability error $>2$; incomplete or error episodes (reward kept in baseline) \\
Optimizer / Router & Adam, $\beta=(0.9, 0.999)$, LR $3\times 10^{-6}$ after 10 warmup steps, gradient clip 1.0; router frozen \\
Sampling / Async runtime & Temperature 1.0, top-$p$ 1.0; 4 groups in flight per engine; $\Wmax = 32$ (buffer 1,584 groups) \\
Seeds & One run per allocation \\
Evaluation & None; systems-level study only \\
\bottomrule
\end{tabular}

\end{table}

\begin{table}[htbp]
\caption{Agentic RL cluster allocation and parallelism across train:rollout node ratios on 16 nodes $\times$ 4 GB200 GPUs (8 GPUs per trainer replica with sequence packing and full activation recomputation).}
\label{tab:swe_parallelism}
\centering
\small
\begin{tabular}{@{}lcclcr@{}}
\toprule
Ratio & Train / rollout GPUs & Trainer parallelism & Trainer DP & Rollout engines & In-flight groups ($C$) \\
\midrule
4:12 & 16 / 48 & TP4 CP2 EP4 & 2 & 48 $\times$ TP1 & 192 \\
6:10 & 24 / 40 & TP4 CP2 EP4 & 3 & 40 $\times$ TP1 & 160 \\
8:8  & 32 / 32 & TP4 CP2 EP4 & 4 & 32 $\times$ TP1 & 128 \\
12:4 & 48 / 16 & TP4 CP2 EP4 & 6 & 16 $\times$ TP1 & 64 \\
\bottomrule
\end{tabular}

\end{table}

\begin{table}[htbp]
\caption{Agentic RL throughput, staleness, and mismatch metrics across train:rollout node ratios.}
\label{tab:swe}
\centering
\small
\setlength{\tabcolsep}{3.6pt}
\begin{tabular}{lrrrrrrrrrl}
\toprule
Train:rollout & $C/B$ & Steps/h & Hours to & Trainer & \multicolumn{3}{c}{Staleness} & Prob. & Masked & Regime \\
\cmidrule(lr){6-8}
 nodes & & & 60 steps & idle & steady & last 5 & last 5 & error & rows & \\
 & & & & & mean & mean & median & & & \\
\midrule
4:12 & 4.00 & 7.8 & 7.7 & 0\% & 7.9 & 10.3 & 10.2 & 1.229 & 10.8\% & train-bound \\
6:10 & 3.33 & 6.9 & 8.5 & 39\% & 3.8 & 3.9 & 3.0 & 1.148 & 7.1\% & rollout-bound \\
8:8 & 2.67 & 5.2 & 10.8 & 62\% & 2.9 & 2.9 & 2.6 & 1.153 & 8.4\% & rollout-bound \\
12:4 & 1.33 & 2.6 & 20.7 & 87\% & 1.4 & 1.4 & 1.3 & 1.081 & 5.8\% & rollout-bound \\
\bottomrule
\end{tabular}

\end{table}

\FloatBarrier
\section{Additional Results}
\label{app:additional_results}

\subsection{Per-Run Results}
\label{app:per_run}

\Tab{tab:runs4b} and \Tab{tab:runs30b} report metrics for all 59 reasoning RL runs, with training data staleness and mean step time computed over steps 51--300 (truncated at the collapse checkpoint for collapsed runs, and excluding the two warm-up steps after each Slurm checkpoint restart for step time).
\Tab{tab:cap_sweep} extracts the full $\Wmax \in \{2, 4, 8, 12, 16, 28, 64\}$ sweep on Qwen3-4B under sample-level loss at the 1:7 and 2:6 allocations to compare step time, staleness, and final AIME accuracy side by side.
The eight collapsed runs are summarized in \Tab{tab:collapsed} in \App{app:diagnostics}.
The logprob diff columns list the median over the same window alongside the full-run maximum.

\begin{table}[htbp]
\caption{All Qwen3-4B reasoning RL runs. Runs are labeled \emph{collapsed} if final AIME falls below the SFT baseline (34.2\%) and \emph{degraded} if final AIME drops by at least 5\,pp from peak.}
\label{tab:runs4b}
\centering
\small
\setlength{\tabcolsep}{4pt}
\begin{tabular}{llrrrrrlll}
\toprule
Loss & Ratio & $W_{\max}$ & Staleness & Step (s) & \multicolumn{2}{c}{Logprob diff} & Peak (step) & Final (step) & Outcome \\
\cmidrule(lr){6-7}
 &  &  &  &  & median & max & \multicolumn{2}{c}{AIME24/25 avg@32 (\%)} & \\
\midrule
sample & 1:7 & 2 & 2.0 & 307 & 0.012 & 0.013 & 58.2 (275) & 57.0 (300) & stable \\
sample & 1:7 & 4 & 4.0 & 307 & 0.013 & 0.014 & 59.8 (275) & 59.2 (300) & stable \\
sample & 1:7 & 8 & 8.0 & 322 & 0.014 & 0.017 & 58.1 (250) & 56.1 (300) & stable \\
sample & 1:7 & 12 & 12.0 & 333 & 0.016 & 0.023 & 59.1 (300) & 59.1 (300) & stable \\
sample & 1:7 & 16 & 15.9 & 340 & 0.020 & 0.029 & 59.8 (300) & 59.8 (300) & stable \\
sample & 1:7 & 28 & 27.3 & 340 & 0.042 & 20.9 & 52.7 (125) & 0.0 (300) & \textbf{collapsed} \\
sample & 1:7 & 64 & 31.0 & 383 & 0.038 & 24.5 & 54.0 (125) & 0.0 (300) & \textbf{collapsed} \\
sample & 2:6 & 2 & 1.8 & 201 & 0.012 & 0.014 & 58.7 (275) & 58.5 (300) & stable \\
sample & 2:6 & 4 & 2.9 & 156 & 0.012 & 0.014 & 60.2 (275) & 58.6 (300) & stable \\
sample & 2:6 & 8 & 3.1 & 161 & 0.012 & 0.014 & 59.7 (275) & 59.7 (300) & stable \\
sample & 2:6 & 12 & 3.2 & 158 & 0.012 & 0.014 & 58.5 (275) & 57.8 (300) & stable \\
sample & 2:6 & 16 & 2.8 & 154 & 0.013 & 0.014 & 60.4 (300) & 60.4 (300) & stable \\
sample & 2:6 & 28 & 3.2 & 159 & 0.012 & 0.013 & 59.2 (300) & 59.2 (300) & stable \\
sample & 2:6 & 64 & 3.0 & 164 & 0.013 & 0.014 & 58.4 (300) & 58.4 (300) & stable \\
sample & 3:5 & 12 & 2.2 & 166 & 0.012 & 0.013 & 58.1 (275) & 57.3 (300) & stable \\
sample & 3:5 & 16 & 2.2 & 166 & 0.012 & 0.013 & 58.4 (300) & 58.4 (300) & stable \\
sample & 3:5 & 28 & 2.2 & 168 & 0.013 & 0.013 & 59.0 (300) & 59.0 (300) & stable \\
\midrule
token & 1:7 & 12 & 12.0 & 299 & 0.018 & 0.022 & 58.4 (300) & 58.4 (300) & stable \\
token & 1:7 & 16 & 15.9 & 334 & 0.027 & 3.4 & 46.6 (50) & 0.0 (300) & \textbf{collapsed} \\
token & 1:7 & 20 & 19.9 & 305 & 0.037 & 29.5 & 46.7 (50) & 0.8 (300) & \textbf{collapsed} \\
token & 1:7 & 28 & 26.4 & 291 & 0.038 & 12.9 & 46.9 (50) & 0.0 (300) & \textbf{collapsed} \\
token & 2:6 & 12 & 3.0 & 144 & 0.013 & 0.014 & 59.3 (250) & 58.3 (300) & stable \\
token & 2:6 & 16 & 2.7 & 144 & 0.013 & 0.014 & 59.5 (300) & 59.5 (300) & stable \\
token & 2:6 & 20 & 2.7 & 145 & 0.013 & 0.014 & 59.6 (300) & 59.6 (300) & stable \\
token & 2:6 & 28 & 3.2 & 143 & 0.014 & 0.014 & 58.2 (300) & 58.2 (300) & stable \\
\bottomrule
\end{tabular}

\end{table}

\begin{table}[htbp]
\caption{All Qwen3-30B-A3B reasoning RL runs (SFT baseline 56.5\%). $^{\dagger}$Run terminated before step 300 or has no step-300 checkpoint evaluation; the latest evaluated checkpoint is reported as the final result.}
\label{tab:runs30b}
\centering
\small
\setlength{\tabcolsep}{3.5pt}
\begin{tabular}{lllrrrrrlll}
\toprule
Loss & Ratio & R3 & $W_{\max}$ & Staleness & Step (s) & \multicolumn{2}{c}{Logprob diff} & Peak (step) & Final (step) & Outcome \\
\cmidrule(lr){7-8}
 &  &  &  &  &  & median & max & \multicolumn{2}{c}{AIME24/25 avg@32 (\%)} & \\
\midrule
sample & 1:7 & off & 12 & 12.0 & 490 & 0.031 & 0.035 & 71.6 (300) & 71.6 (300) & stable \\
sample & 1:7 & off & 16 & 16.0 & 494 & 0.031 & 0.033 & 70.9 (250) & 69.9 (300) & stable \\
sample & 1:7 & off & 28 & 27.6 & 466 & 0.035 & 0.047 & 69.6 (250) & 63.1 (300) & degraded \\
sample & 2:6 & off & 12 & 11.4 & 264 & 0.031 & 0.033 & 71.0 (300) & 71.0 (300) & stable \\
sample & 2:6 & off & 16 & 14.9 & 263 & 0.031 & 0.033 & 69.9 (225) & 69.3 (300) & stable \\
sample & 2:6 & off & 28 & 21.8 & 277 & 0.033 & 0.039 & 71.2 (300) & 71.2 (300) & stable \\
sample & 3:5 & off & 12 & 2.2 & 263 & 0.031 & 0.033 & 71.7 (300) & 71.7 (300) & stable \\
sample & 3:5 & off & 16 & 2.1 & 266 & 0.030 & 0.033 & 70.0 (300) & 70.0 (300) & stable \\
sample & 3:5 & off & 28 & 2.1 & 275 & 0.030 & 0.032 & 71.3 (225) & 70.9 (300) & stable \\
\midrule
sample & 1:7 & on & 12 & 7.7 & 531 & 0.013 & 0.014 & 71.0 (275) & 70.9 (300) & stable \\
sample & 1:7 & on & 16 & 7.4 & 524 & 0.013 & 0.014 & 69.7 (200) & 69.7 (300) & stable \\
sample & 1:7 & on & 28 & 8.7 & 512 & 0.013 & 0.015 & 71.5 (275) & 70.1 (300) & stable \\
sample & 2:6 & on & 12 & 2.3 & 404 & 0.012 & 0.013 & 70.7 (300) & 70.7 (300) & stable \\
sample & 2:6 & on & 16 & 2.1 & 385 & 0.012 & 0.013 & 70.6 (300) & 70.6 (300) & stable \\
sample & 2:6 & on & 28 & 2.1 & 393 & 0.012 & 0.013 & 70.4 (300) & 70.4 (300) & stable \\
sample & 3:5 & on & 12 & 2.0 & 406 & 0.012 & 0.013 & 71.5 (300) & 71.5 (300) & stable \\
sample & 3:5 & on & 16 & 2.1 & 410 & 0.012 & 0.013 & 70.7 (300) & 70.7 (300) & stable \\
sample & 3:5 & on & 28 & 2.1 & 401 & 0.012 & 0.013 & 70.4 (300) & 70.4 (300) & stable \\
\midrule
token & 1:7 & off & 12 & 12.0 & 449 & 0.032 & 0.035 & 71.8 (300) & 71.8 (300) & stable \\
token & 1:7 & off & 16 & 16.0 & 443 & 0.033 & 0.035 & 70.9 (300) & 70.9 (300) & stable \\
token & 1:7 & off & 20 & 19.9 & 439 & 0.034 & 11.9 & 68.1 (150) & 16.5 (250) & \textbf{collapsed}$^{\dagger}$ \\
token & 1:7 & off & 28 & 27.5 & 397 & 0.039 & 7.4 & 65.4 (75) & 0.0 (150) & \textbf{collapsed}$^{\dagger}$ \\
token & 2:6 & off & 12 & 11.2 & 229 & 0.032 & 0.034 & 71.0 (300) & 71.0 (300) & stable \\
token & 2:6 & off & 16 & 15.0 & 233 & 0.032 & 0.035 & 69.9 (275) & 69.7 (300) & stable \\
token & 2:6 & off & 20 & 17.5 & 248 & 0.034 & 0.039 & 70.4 (300) & 70.4 (300) & stable \\
token & 2:6 & off & 28 & 19.6 & 236 & 0.032 & 15.0 & 69.2 (175) & 13.6 (275) & \textbf{collapsed}$^{\dagger}$ \\
\midrule
token & 1:7 & on & 12 & 7.7 & 465 & 0.013 & 0.015 & 71.5 (275) & 70.7 (300) & stable \\
token & 1:7 & on & 16 & 8.3 & 479 & 0.014 & 0.015 & 70.7 (250) & 70.1 (300) & stable \\
token & 1:7 & on & 20 & 10.3 & 464 & 0.014 & 0.016 & 72.0 (275) & 70.5 (300) & stable \\
token & 1:7 & on & 28 & 10.3 & 466 & 0.014 & 0.016 & 70.4 (300) & 70.4 (300) & stable \\
token & 2:6 & on & 12 & 2.2 & 364 & 0.012 & 0.014 & 71.0 (275) & 70.8 (300) & stable \\
token & 2:6 & on & 16 & 2.2 & 377 & 0.012 & 0.014 & 70.2 (300) & 70.2 (300) & stable \\
token & 2:6 & on & 20 & 2.2 & 365 & 0.012 & 0.013 & 70.3 (300) & 70.3 (300) & stable \\
token & 2:6 & on & 28 & 2.2 & 363 & 0.013 & 0.014 & 70.1 (300) & 70.1 (300) & stable \\
\bottomrule
\end{tabular}

\end{table}

\begin{table}[htbp]
\caption{Mean step time, training data staleness, and final AIME accuracy across $\Wmax$ values on Qwen3-4B (sample-level loss).}
\label{tab:cap_sweep}
\centering
\small
\begin{tabular}{llrrrrrrr}
\toprule
 & $\Wmax$ & 2 & 4 & 8 & 12 & 16 & 28 & 64 \\
\midrule
\multirow{3}{*}{\textbf{1:7}} & Step time (s) & 307 & 307 & 322 & 333 & 340 & 340 & 383 \\
 & Staleness & 2.0 & 4.0 & 8.0 & 12.0 & 15.9 & 27.3 & 31.0 \\
 & Final AIME (\%) & 57.0 & 59.2 & 56.1 & 59.1 & 59.8 & 0.0 & 0.0 \\
\midrule
\multirow{3}{*}{\textbf{2:6}} & Step time (s) & 201 & 156 & 161 & 158 & 154 & 159 & 164 \\
 & Staleness & 1.8 & 2.9 & 3.1 & 3.2 & 2.8 & 3.2 & 3.0 \\
 & Final AIME (\%) & 58.5 & 58.6 & 59.7 & 57.8 & 60.4 & 59.2 & 58.4 \\
\bottomrule
\end{tabular}
\end{table}

\subsection{R3 Routing-Metadata Transport and Regime Shift}
\label{app:r3_transport}

\begin{figure}[htbp]
  \centering
  \includegraphics[width=\textwidth]{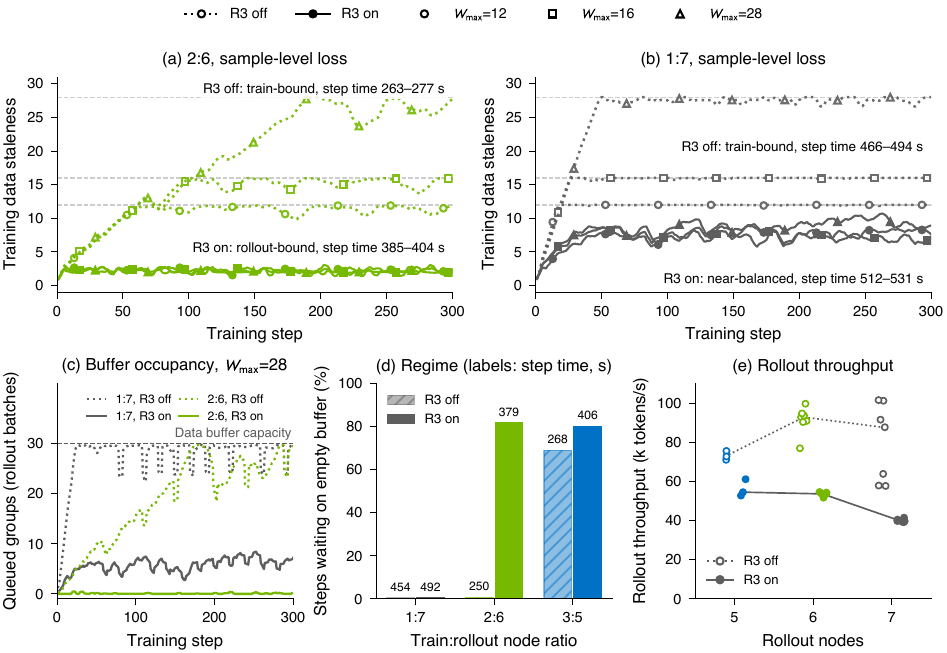}
  \caption{Regime shift on Qwen3-30B-A3B under the default R3 routing-metadata transport across node ratios and $\Wmax$: per-step training data staleness under sample-level loss at (a) 2:6 and (b) 1:7, (c) data buffer occupancy at $\Wmax=28$, (d) fraction of steps waiting on an empty buffer with mean step times annotated, and (e) rollout token throughput across rollout node counts.}
  \label{fig:r3_regime}
\end{figure}

\begin{table}[htbp]
\caption{Step-time breakdown under Eq.~\eqref{eq:step_time} ($\Tstep \approx \max(\Ttrain + \Tovhtrain, \Troll + \Tovhroll)$) and staleness on Qwen3-30B-A3B with R3 enabled under the default routing-metadata transport.}
\label{tab:throughput_r3}
\centering
\small
\setlength{\tabcolsep}{3.6pt}
\adjustbox{max width=\textwidth}{\begin{tabular}{lrrrrrcl}
\toprule
 & Step time & Fwd+bwd & Train step & Rollout step & Trainer & Staleness at & \\
Ratio & $\Tstep$ (s) & $\Ttrain$ (s) & $\Ttrain{+}\Tovhtrain$ (s) & $\Troll{+}\Tovhroll$ (s) & idle (\%) & $\Wmax$ = 12 / 16 / 28 & Regime \\
\midrule
1:7 & 523 & 456 & 523 & 510 & 0.0 & 7.7 / 7.4 / 8.7 & train-bound (near-balanced) \\
2:6 & 394 & 231 & 268 & 393 & 31.9 & 2.3 / 2.1 / 2.1 & rollout-bound \\
3:5 & 406 & 159 & 193 & 406 & 52.4 & 2.0 / 2.1 / 2.1 & rollout-bound \\
\bottomrule
\end{tabular}
}
\end{table}

\subsubsection{Regime Shift Under Default Transport}
As shown in \Fig{fig:r3_regime}e and Tables~\ref{tab:throughput} and~\ref{tab:throughput_r3}, enabling R3 under the default miles-v0.1.2 configuration reduces rollout token throughput to 41\%, 56\%, and 66\% of the R3-off rate at node ratios of 1:7, 2:6, and 3:5, respectively, while changing forward + backward time $\Ttrain$ by only 3--7\%.
This asymmetric slowdown shifts the balance point from 2.20 to 1.03 training nodes.
With both node ratio and $\Wmax$ held fixed, \Fig{fig:r3_regime}a, \Fig{fig:r3_regime}c, and \Fig{fig:r3_regime}d show that the 2:6 allocation shifts from mildly train-bound operation (staleness 11.4--21.8, with buffer occupancy climbing toward capacity and 0\% empty-buffer waiting) to rollout-bound operation (staleness 2.1--2.3, with an empty data buffer and over 80\% of steps waiting on rollout) across all tested $\Wmax$ values.
Similarly, \Fig{fig:r3_regime}b--d show that the 1:7 allocation shifts to near-balanced train-bound operation with zero trainer idle time and no regeneration, stabilizing at 900--1,500 queued groups and a staleness of 7.4--10.3 across $\Wmax\in\{12,16,20,28\}$ under both loss aggregations.
As shown in \Fig{fig:r3_regime}d, step time increases at every allocation, reducing the 300-step speedup of 2:6 over 1:7 to $1.27$--$1.33\times$.
Across all R3-enabled runs, per-step staleness never exceeds 14.4, and no collapses occur.
Short 12-step profiling runs with R3 enabled estimate the balance point at 1.03 training nodes, matching the 300-step measurement.
These default-transport R3 runs remain below the high-staleness regime where R3-off collapses occur and therefore do not isolate whether R3 improves staleness tolerance.

\subsubsection{Transport Bottleneck Analysis and Optimizations}
Profiling attributes this rollout slowdown to routing-metadata serialization and CPU-side processing rather than an inherent algorithmic cost of R3.
For Qwen3-30B-A3B (48 MoE layers, top-8 routing, 32-bit expert indices), routing metadata adds 1,536\,B per token, which base64 encoding inside SGLang's HTTP JSON response expands to 2,048\,B.
Across 3,072 responses of 5,000--6,800 tokens each, batch payload size grows from under 1\,GB without R3 (0.59\,GB in controlled 2:6 profiling) to over 33\,GB.
Receiving thousands of concurrent multi-megabyte JSON responses through a single \texttt{httpx}/\texttt{httpcore} connection pool saturates the rollout client event loop with pool scans, string allocation, and base64 decoding.
Separately, serial Ray object-store writes ($\approx$12\,GB per batch) increase batch post-processing time from 1--2\,s to $\approx$9\,s per step.
On the trainer side, unrestricted multi-threaded PyTorch CPU thread pools across co-located GPU ranks contend during per-sample copies into pinned memory.

Four modifications to miles substantially reduce this transport and CPU overhead without altering the loss definitions, sampling precision, or exact expert-routing indices.
First, to reduce wire volume, we patch SGLang's detokenizer, tokenizer manager, and HTTP server to emit a length-prefixed binary response (\texttt{application/vnd.miles.routing-v1}) packing an 8-byte header length, JSON metadata, and raw little-endian \texttt{int16} routing bytes after bounds-checking expert IDs.
The trainer converts these indices back to \texttt{int32} upon receipt.
This format reduces routing wire volume from 2,048 to 768 bytes per token (37.5\% of base64 \texttt{int32}) and bypasses JSON string scanning and base64 codecs entirely.
Second, we relieve client event-loop contention by partitioning rollout concurrency across multiple round-robin \texttt{httpx.AsyncClient} pools (e.g., four pools) and subclassing \texttt{httpcore.AsyncConnectionPool} to eliminate redundant per-connection idle scans.
Third, we replace standard-library JSON decoding with \texttt{msgspec.json.Decoder} and enable validated \texttt{pybase64} decoding to accelerate metadata parsing and fallback paths.
Fourth, on the trainer side, bounding CPU intra-op threads (\texttt{OMP\_NUM\_THREADS=1}, \texttt{MKL\_NUM\_THREADS=1}, and \texttt{torch.set\_num\_threads(1)}) when R3 is active eliminates cross-rank thread contention, reducing trainer-side routing preparation from $\approx$70\,s to 1.2\,s per step.

\begin{table}[htbp]
\caption{Controlled 30-step profiling of R3 routing-metadata transport optimizations on Qwen3-30B-A3B (eight H200 nodes, 2:6 node ratio, $\Wmax=16$, means over steps 5--29).}
\label{tab:r3_transport}
\centering
\small
\setlength{\tabcolsep}{4pt}
\begin{tabularx}{\textwidth}{@{}>{\raggedright\arraybackslash}Xrrrr@{}}
\toprule
Configuration & Routing wire & Fwd+bwd & Rollout step & Step time \\
 & (B/token) & $\Ttrain$ (s) & $\Troll{+}\Tovhroll$ (s) & $\Tstep$ (s) \\
\midrule
R3 off (default runtime) & -- & 149.6 & 150.7 & 161.5 \\
\midrule
R3 on, 96 CPU threads, 1 pool & 2,048 & 150.9 & 294.0 & 294.0 \\
R3 on, 1 thread, 1 pool, fast decode & 2,048 & 152.4 & 240.0 & 239.9 \\
R3 on, 1 thread, 4 reduced-scan pools, fast decode & 2,048 & 147.7 & 159.3 & 170.3 \\
R3 on, 1 thread, 4 reduced-scan pools, fast decode, \texttt{int16} wire & 768 & 152.4 & 112.2 & 171.6 \\
\bottomrule
\end{tabularx}
\end{table}

As shown in \Tab{tab:r3_transport}, combining four reduced-scan HTTP pools, fast decoding, and single-threaded trainer preparation reduces rollout step time from 294.0\,s to 159.3\,s, bringing overall step time within 5.4\% of the R3-off baseline.
Adding the lossless \texttt{int16} binary wire format further lowers rollout step time to 112.2\,s, eliminating the rollout bottleneck at this node ratio.
These transport optimizations were validated in 30-step H200 profiling rather than re-run across the 300-step GB300 sweep.

\subsection{Queueing Relation Validation and Staleness Decomposition}
\label{app:decomposition}

\begin{figure}[htbp]
  \centering
  \includegraphics[width=0.85\textwidth]{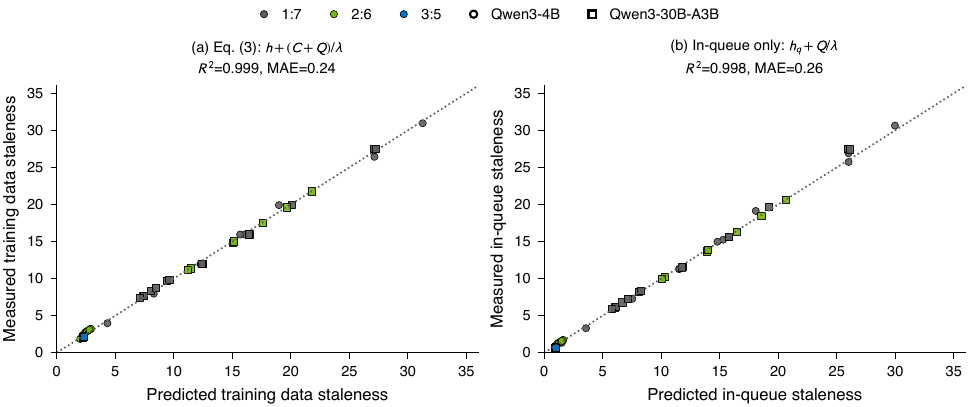}
  \caption{Measured and predicted training data staleness across all 59 reasoning RL runs using (a) Eq.~\eqref{eq:staleness_relation} with measured arrival count $\lambda$ and (b) the in-queue term alone, with unit slope and one shared offset per panel.}
  \label{fig:queueing_check}
\end{figure}

\Fig{fig:queueing_check}a compares Eq.~\eqref{eq:staleness_relation} against measured staleness across all 59 reasoning RL runs using $C=256$, logged buffer occupancy $Q$, and the logged per-step arrival count (which equals the per-step dequeue count $\lambda$ in steady state).
With unit slope and a single shared offset $h=0.84$ across all runs, Eq.~\eqref{eq:staleness_relation} reproduces steady-state staleness over 1.8--31.0 with $R^2=0.999$, a mean absolute error of 0.24, and a maximum error of 0.93.
This constant offset reflects discrete version increments and the earliest-prefill convention within each prompt group.
Using logged occupancy and per-step arrival counts, this check confirms steady-state consistency between the staleness counter and queue telemetry.

\begin{figure}[htbp]
  \centering
  \includegraphics[width=\textwidth]{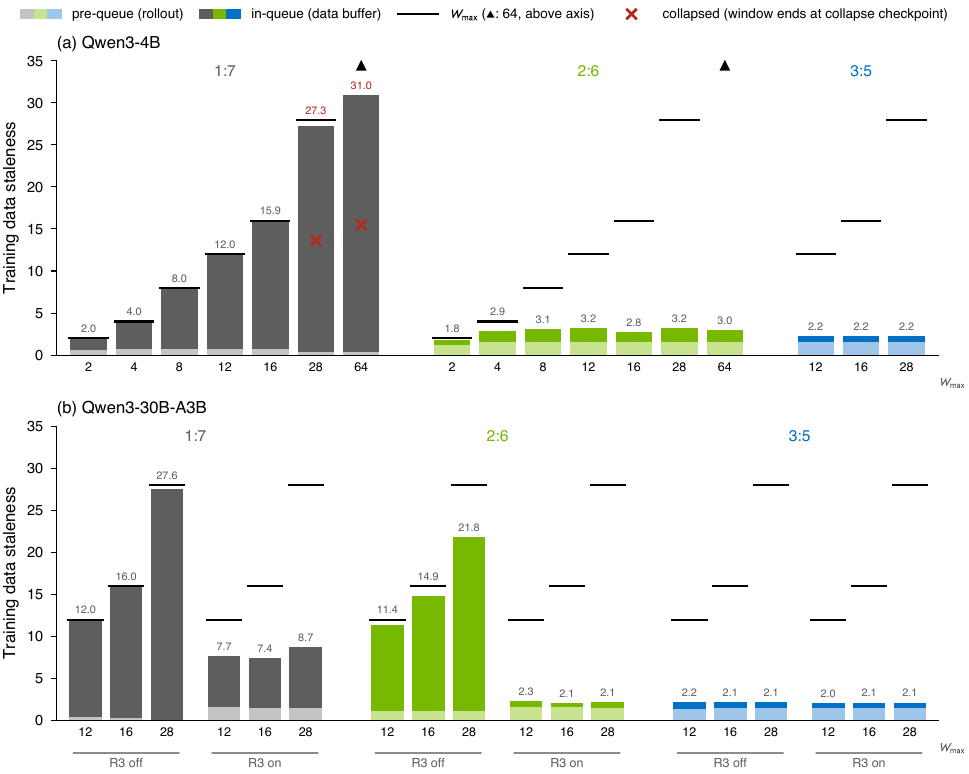}
  \caption{Pre-queue (light) and in-queue (dark) staleness decomposition across sample-level runs. Black ticks denote $\Wmax$, triangles indicate $\Wmax=64$, and collapsed runs terminate at the collapse checkpoint.}
  \label{fig:decomposition}
\end{figure}

\Fig{fig:decomposition} shows the decomposition of total staleness into pre-queue and in-queue components.
Rollout-bound runs away from the balance point accrue $\approx$1.5 pre-queue staleness during generation and under 1.0 (0.55--0.74) in the data buffer, whereas the near-balanced rollout-bound Qwen3-4B 2:6 runs ($\Wmax\ge 4$) accumulate 1.26--1.69 in the buffer due to transient queueing near matched throughput.
In contrast, train-bound runs away from the balance point with $\Wmax\ge 8$ accumulate 89--99.8\% of total staleness inside the buffer, while the near-balanced train-bound 1:7 R3-enabled runs accumulate 79--83\% (79--85\% including token-level runs).
In our reasoning RL sweeps, staleness above 2 therefore originates primarily from buffer queueing.

\subsection{Per-Step Stability Traces on Qwen3-4B}
\label{app:stab4b_traces}

\begin{figure}[htbp]
  \centering
  \includegraphics[width=0.84\textwidth]{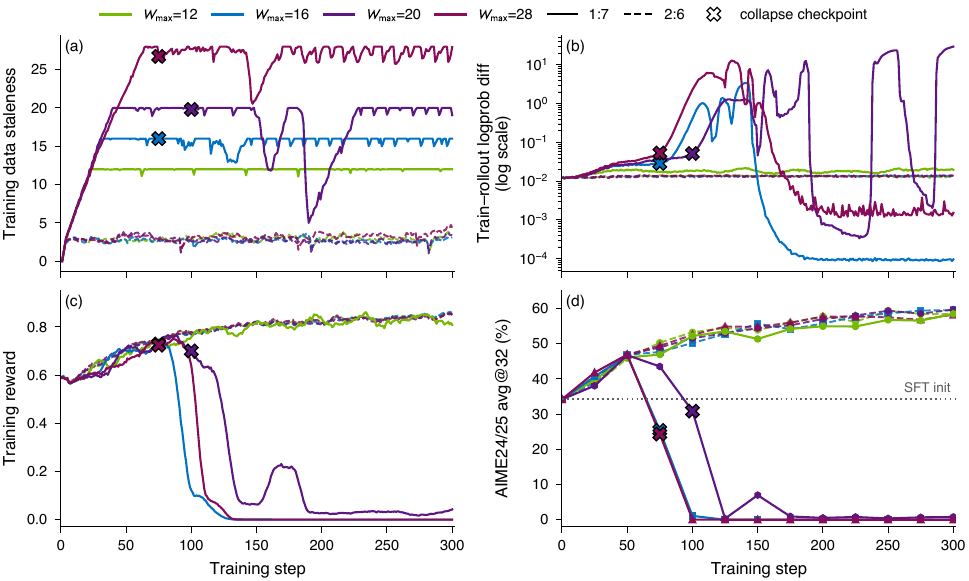}
  \caption{Per-step staleness, logprob diff, training reward, and AIME accuracy on Qwen3-4B with token-level loss at 1:7 (solid) and 2:6 (dashed). Crosses mark collapse checkpoints.}
  \label{fig:stab4b_token}
\end{figure}

\begin{figure}[htbp]
  \centering
  \includegraphics[width=0.84\textwidth]{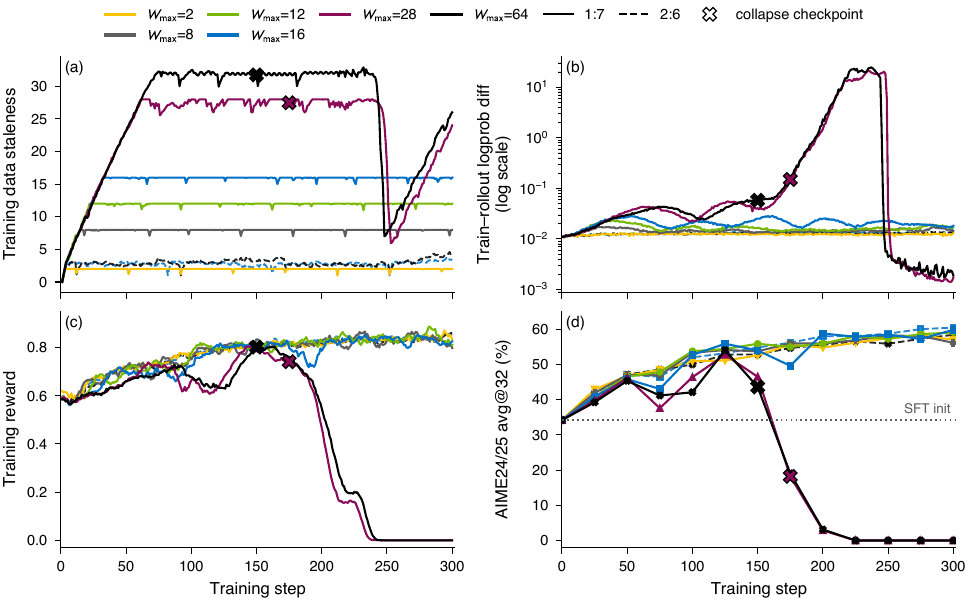}
  \caption{Per-step staleness, logprob diff, training reward, and AIME accuracy on Qwen3-4B with sample-level loss at 1:7 (solid) and 2:6 (dashed). Crosses mark collapse checkpoints.}
  \label{fig:stab4b_sample}
\end{figure}

Figures~\ref{fig:stab4b_token} and~\ref{fig:stab4b_sample} show per-step trajectories of training data staleness, train--rollout logprob diff, training reward, and AIME accuracy across the Qwen3-4B sweeps under token-level and sample-level loss.
Across both loss aggregations, all near-balanced 2:6 runs (dashed curves) keep staleness at 1.8--3.2 and logprob diff near its initial baseline of approximately 0.012--0.015, progressing smoothly to 57.8--60.4\% AIME accuracy without collapse.
At the train-bound 1:7 allocation (solid curves), staleness rises linearly to $\Wmax$ (or the buffer-capacity bound) within the first 30--60 steps, and stability diverges sharply between objectives.
Under token-level loss (\Fig{fig:stab4b_token}), only $\Wmax=12$ (staleness 12.0) remains stable, whereas $\Wmax \in \{16, 20, 28\}$ (staleness 15.9--26.4) all collapse early at steps 75--100.
Under sample-level loss (\Fig{fig:stab4b_sample}), training remains stable through $\Wmax=16$ (staleness 15.9, reaching 59.8\% AIME accuracy) and collapses only at $\Wmax=28$ and $\Wmax=64$ (staleness 27.3 and 31.0), occurring substantially later at steps 175 and 150.
In every collapsing trace, panel (b) shows logprob diff climbing ahead of both the downstream AIME drop in panel (d) and the delayed training-reward collapse in panel (c), which occurs 20--59 steps after the collapse checkpoint, before surging by two to three orders of magnitude as AIME accuracy falls to 0.0\%.

\subsection{Collapse Summary and Diagnostic Signals}
\label{app:diagnostics}

\begin{figure}[htbp]
  \centering
  \includegraphics[width=\textwidth]{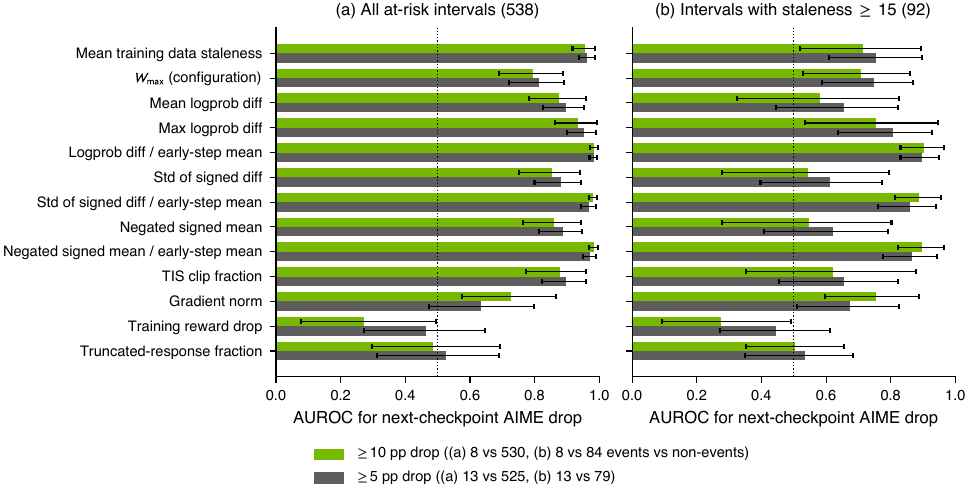}
  \caption{AUROC of online signals over the 25 steps preceding checkpoint $m$ for predicting an AIME drop of at least 10\,pp (green) or 5\,pp (dark gray) at checkpoint $m+25$, across (a) all 538 intervals and (b) the 92 intervals with staleness $\ge 15$. Error bars show 90\% run-level bootstrap intervals.}
  \label{fig:auroc}
\end{figure}

\Tab{tab:collapsed} summarizes key timing and truncation metrics for all eight runs that experience run-level collapse, and \Fig{fig:auroc} reports the early-warning AUROC of online diagnostic signals across all evaluation intervals and within the high-staleness regime ($\ge 15$).
As detailed in \Tab{tab:collapsed}, every collapse occurs under a train-bound allocation with training data staleness between 15.9 and 31.0 (five runs on Qwen3-4B and three on Qwen3-30B-A3B without R3), producing a single-interval AIME drop of 10.4--36.9\,pp at steps 75--225.
Across all eight collapses, the $2\times$ early-step logprob diff threshold triggers 16--160 steps (median 46.5 steps) before training reward halves, and precedes the collapse checkpoint in six of eight runs (crossing 3--4 steps afterward in the remaining two).
The truncated-response fraction remains low at 0.01--0.20 prior to collapse before climbing to 0.96--1.00 during the final 10 steps, confirming that response truncation is a late symptom rather than an early warning signal.
In \Fig{fig:auroc}, mean training data staleness achieves high AUROC with narrow 90\% run-level bootstrap intervals across all 538 intervals (panel a) primarily by separating low-staleness from high-staleness runs.
Within the 92 high-staleness intervals (panel b), staleness, $\Wmax$, and unnormalized mismatch statistics degrade to AUROCs of 0.54--0.76 for $\ge 10$\,pp drops with wide confidence intervals, whereas normalizing logprob diff, signed-diff standard deviation, or negated signed mean by each run's early-step mean retains AUROCs of 0.89--0.90 (and 0.86--0.90 for $\ge 5$\,pp drops) with tighter uncertainty bounds.
Training-reward drop and truncated-response fraction remain near or below 0.50 in both panels, indicating no reliable predictive value ahead of accuracy drops.

\begin{table}[htbp]
\caption{Summary of the eight runs with run-level collapse. Collapse checkpoint denotes each run's first $\ge 10$\,pp drawdown checkpoint from its prior AIME peak.}
\label{tab:collapsed}
\centering
\small
\setlength{\tabcolsep}{4pt}
\adjustbox{max width=\textwidth}{\begin{tabular}{lccccccc}
\toprule
Run & Staleness & Collapse checkpoint & AIME drop & 2$\times$ crossing & Reward halves & Trunc.\ before & Trunc.\ final \\
 & & (step) & (pp) & (step) & (step) & collapse & 10 steps \\
\midrule
4B, 1:7, $W_{\max}$=16, token & 15.9 & 75 & 21.2 & 79 & 95 & 0.12 & 1.00 \\
4B, 1:7, $W_{\max}$=20, token & 19.9 & 100 & 15.9 & 63 & 129 & 0.10 & 0.96 \\
4B, 1:7, $W_{\max}$=28, sample & 27.3 & 175 & 34.5 & 45 & 205 & 0.01 & 1.00 \\
4B, 1:7, $W_{\max}$=28, token & 26.4 & 75 & 22.6 & 57 & 107 & 0.09 & 1.00 \\
4B, 1:7, $W_{\max}$=64, sample & 31.0 & 150 & 10.4 & 56 & 209 & 0.20 & 1.00 \\
30B-A3B, 1:7, $W_{\max}$=20, R3 off, token & 19.9 & 200 & 36.9 & 186 & 222 & 0.01 & 1.00 \\
30B-A3B, 1:7, $W_{\max}$=28, R3 off, token & 27.5 & 100 & 27.9 & 103 & 132 & 0.07 & 0.99 \\
30B-A3B, 2:6, $W_{\max}$=28, R3 off, token & 19.6 & 225 & 35.5 & 215 & 258 & 0.01 & 1.00 \\
\bottomrule
\end{tabular}
}
\end{table}

\end{document}